\documentclass[letterpaper]{article}

\usepackage[preprint]{aaai2027}
\usepackage[hyphens]{url}

\usepackage{graphicx}
\usepackage{natbib}
\usepackage{caption}
\usepackage{booktabs}
\usepackage{amsmath}
\usepackage{amssymb}
\usepackage{tabularx}
\usepackage{array}

\newcolumntype{C}{>{\centering\arraybackslash}X}

\begin{document}

\title{Temporal-Physiological Gaze Tracking Model under Edge Resource Constraints}

\author{%
  Shilei Huang\textsuperscript{1},
  Mingxu Zhou\textsuperscript{2},
  Yitao Jin\textsuperscript{3},
  Jialiang Liang\textsuperscript{4},
  Yuxiang Ren\textsuperscript{5}\corresponding
}
\affiliations{%
  \textsuperscript{1}University of New South Wales \qquad
  \textsuperscript{2}Tianjin University\\
  \textsuperscript{3}University of Electronic Science and Technology of China\\
  \textsuperscript{4}Xinjiang University \qquad
  \textsuperscript{5}Nanjing University%
}

\maketitle

\begin{abstract}
Accurate gaze tracking is essential for augmented reality (AR) glasses, yet reliable estimation on always-on near-eye devices remains challenging because of low-resolution sensing, sparse temporal sampling, and strict computational constraints. We propose a Temporal--Physiological Gaze Tracking Model comprising three coordinated components. The Dynamic Gaze Tracer (DGT) captures short-term oculomotor continuity, Physiology-Informed Regularization (PIR) encourages biomechanically plausible predictions, and Gaze Adaptive Inference (GAI) uses low-cost image-change observations to avoid redundant model executions. In a four-configuration evaluation on TEyeD, the complete estimator achieves a mean angular error of $0.712^\circ$ at $128\times128$ resolution and 15\,FPS. Under a separate six-subject nested leave-one-subject-out protocol at $240\times240$ resolution and 15\,FPS, image-change-based GAI skips 78.38\% of DGT executions while achieving a mean error of $0.803^\circ$, compared with $0.691^\circ$ for full DGT inference. On Raspberry Pi~5, GAI reduces post-segmentation pipeline latency from $52.60\pm1.76$\,ms to $32.28\pm1.15$\,ms, corresponding to a 38.63\% reduction. Qualitative cross-dataset evaluation on Nymeria further indicates temporally stable gaze tracking under realistic egocentric motion.
\end{abstract}


\section{Introduction}

Accurate gaze tracking is a key capability for AR glasses, enabling applications such as foveated rendering, gaze-based interaction, and attention analysis~\cite{Majaranta2014EyeHCI,Patney2016FoveatedRendering}. However, always-on AR devices operate under strict sensing and computational constraints, including reduced image resolution, lower frame rates, limited onboard computation, and tight power budgets~\cite{Kim2019NVGaze,Guo2023LiteGaze,Khamis2018MobileGazeSurvey}. These constraints substantially degrade the performance of existing gaze estimation methods and remain a major barrier to practical deployment.

Recent appearance-based and temporal gaze estimation methods have achieved strong performance under high-quality sensing conditions~\cite{Krafka2016EyeTracking,Kellnhofer2019Gaze360,Abdelrahman2022L2CSNet}. However, most existing approaches assume reliable spatial appearance cues and dense temporal observations, limiting their robustness under the low-resolution and low-frame-rate conditions typical of lightweight AR glasses.

A key observation motivating this work is that human eye movements follow structured physiological dynamics, including bounded rotation ranges, smooth motion continuity, and characteristic velocity profiles~\cite{Bahill1975MainSequence,Leigh2015NeurologyEyeMovements}. These constraints remain valid even when visual observations are degraded, suggesting that physiological priors can provide valuable guidance for robust gaze estimation under resource-constrained sensing conditions.

To address this challenge, we propose a Temporal--Physiological Gaze Tracking Model that combines temporal modeling through the Dynamic Gaze Tracer (DGT), physiology-informed learning via Physiology-Informed Regularization (PIR), and image-change-based deployment through the Gaze Adaptive Inference (GAI) module. GAI monitors frame-to-frame changes in the segmentation stream and selectively refreshes DGT, avoiding unnecessary executions when the observed eye representation remains stable.

On TEyeD, the proposed estimator achieves a mean angular error of 0.712$^\circ$ under the most challenging of the four evaluated configurations (128$\times$128, 15 FPS). In a separate nested-LOSO evaluation, GAI skips 78.38\% of DGT executions while limiting mean error to 0.803$^\circ$ at 240$\times$240 and 15 FPS.

The main contributions of this work are summarized as follows:

\begin{itemize}

\item We propose a \textbf{Temporal--Physiological Gaze Tracking Model} that jointly integrates lightweight temporal modeling and physiology-informed regularization to improve gaze estimation robustness under reduced-resolution and low-frame-rate sensing conditions typical of always-on AR glasses.

\item We introduce a physiology-informed training strategy that improves prediction stability through biomechanical motion constraints; ablations on TEyeD verify the benefit of its two-stage constraint schedule and temporal modeling under degraded sensing.

\item We design an image-change-based \textbf{Gaze Adaptive Inference} strategy based on frame-change routing, last-value hold, emergency execution, and periodic refresh. Nested-LOSO evaluation and Raspberry Pi~5 measurements assess its accuracy--efficiency trade-off independently of the main accuracy and PIR protocols.

\end{itemize}

\section{Related Work}
\subsection{Appearance-based and Temporal Gaze Estimation}

Appearance-based methods learn gaze directly from eye or face images~\cite{Zhang2015AppearanceWild,Krafka2016EyeTracking,Abdelrahman2022L2CSNet}, while recurrent, video-based, and transformer models exploit temporal context~\cite{Kellnhofer2019Gaze360,Park2020VideoEyeTracking,Cheng2021GazeTransformer}. Both families typically assume reliable appearance cues or dense frame streams, and therefore degrade when resolution and sampling rate are reduced on always-on AR glasses.

\subsection{Physiological Priors for Gaze Estimation}

Classical eye models use anatomy and optical geometry~\cite{Morimoto2005EyeGazeSurvey,Hansen2010Survey}, and oculomotor studies establish regularities such as the saccadic main sequence and Listing's law~\cite{Bahill1975MainSequence,Tweed1990ListingLaw}. Learning-based methods have also used geometric consistency and anatomical priors as auxiliary supervision~\cite{Wood2015RenderingEyes,Popovic2023ModelAwareGaze}; our PIR instead regularizes temporal predictions with physiological motion constraints when visual evidence is degraded.

\subsection{Edge-efficient Gaze Tracking}

Edge-oriented work reduces gaze-estimation cost through lightweight architectures, neural architecture search, hardware-aware optimization~\cite{Sandler2018MobileNetV2,Guo2023LiteGaze,Pan2022EdgeViT}, or event-based sensing~\cite{Angelopoulos2021EventBasedGaze,Sen2024EyeTrAES}. Our approach is complementary: it schedules computation from causal changes in the observed eye representation and periodically refreshes the temporal model to bound stale predictions.

\section{Method}

The proposed framework consists of a Temporal--Physiological Learning Module and an image-change-based Gaze Adaptive Inference strategy. The learning module combines spatial feature extraction, temporal modeling, and Physiology-Informed Regularization (PIR) to improve gaze estimation robustness under degraded sensing conditions. At deployment, GAI routes each output to either a full DGT refresh or a low-cost reuse path. An overview of the learning module is shown in Figure~\ref{fig:training_framework}.

\subsection{Temporal-Physiological Learning Module under Edge Resource Constraints}

\begin{figure*}[t]
\centering
\includegraphics[width=\linewidth]
{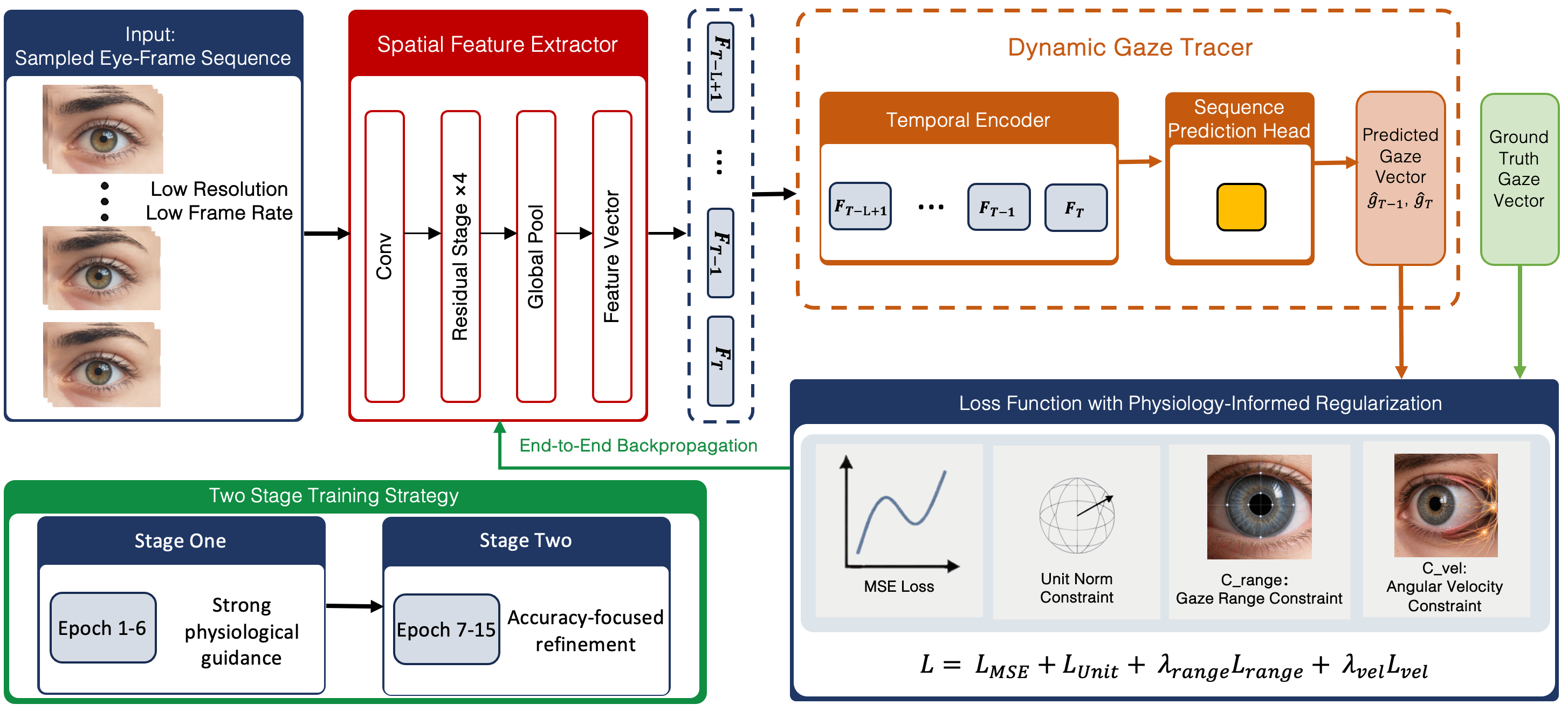}
\caption{Overview of the proposed Dynamic Gaze Tracer (DGT) with
Physiology-Informed Regularization (PIR). A ResNet-18 backbone extracts
frame-wise spatial features, which are aggregated by a temporal encoder to
produce sequence-wise gaze predictions, with $\hat{\mathbf{g}}_T$ used as
the final output. During training, PIR supplements the regression objective
with a unit-norm term, a gaze-range constraint, and an angular-velocity
constraint. The model is optimized using a strong-to-weak two-stage schedule:
physiological guidance is emphasized during initialization and relaxed during
accuracy-focused refinement.}
\label{fig:training_framework}
\end{figure*}

The proposed learning module improves gaze estimation robustness under degraded sensing conditions by combining temporal gaze modeling and Physiology-Informed Regularization (PIR). As illustrated in Figure~\ref{fig:training_framework}, a lightweight spatial encoder extracts frame-level eye features, which are temporally aggregated by the Dynamic Gaze Tracer (DGT). PIR further constrains predictions to biomechanically plausible regions, while a two-stage optimization strategy stabilizes training and improves convergence.

\subsubsection{Spatial Feature Extraction}

Given an eye image $\mathbf{x}_T$, a lightweight spatial encoder extracts a compact feature representation

\begin{equation}
\mathbf{f}_T = \phi_{\text{spatial}}(\mathbf{x}_T),
\end{equation}

where $\mathbf{f}_T$ encodes structural eye cues including pupil appearance, eyelid geometry, and coarse gaze orientation. To provide temporal context, features from the most recent $L$ frames are aggregated into

\begin{equation}
\mathcal{F}_T =
[\mathbf{f}_{T-L+1}, \ldots, \mathbf{f}_T],
\end{equation}

which serves as the input to the Dynamic Gaze Tracer (DGT).

\subsubsection{Dynamic Gaze Tracer (DGT)}

To exploit the temporal continuity of gaze motion under sparse frame-rate sampling, we introduce the \textbf{Dynamic Gaze Tracer (DGT)}, which aggregates information from consecutive frames to recover motion cues unavailable in single-frame observations.

Given the feature sequence

\begin{equation}
\mathcal{F}_T =
[\mathbf{f}_{T-L+1}, \ldots, \mathbf{f}_T],
\end{equation}

the DGT generates a temporally aggregated representation

\begin{equation}
\mathbf{h}_T =
\phi_{\text{temporal}}(\mathcal{F}_T),
\end{equation}

where $\phi_{\text{temporal}}(\cdot)$ is implemented as a two-layer GRU with hidden size 256 and dropout 0.3. The resulting representation is mapped to a 3D gaze direction estimate through

\begin{equation}
\hat{\mathbf{g}}_T =
f_{\text{reg}}(\mathbf{h}_T),
\end{equation}

where $\hat{\mathbf{g}}_T \in \mathbb{R}^{3}$ denotes the predicted gaze direction vector.

\subsubsection{Physiology-Informed Regularization (PIR)}

\begin{figure*}[t]
\centering
\includegraphics[width=\linewidth]{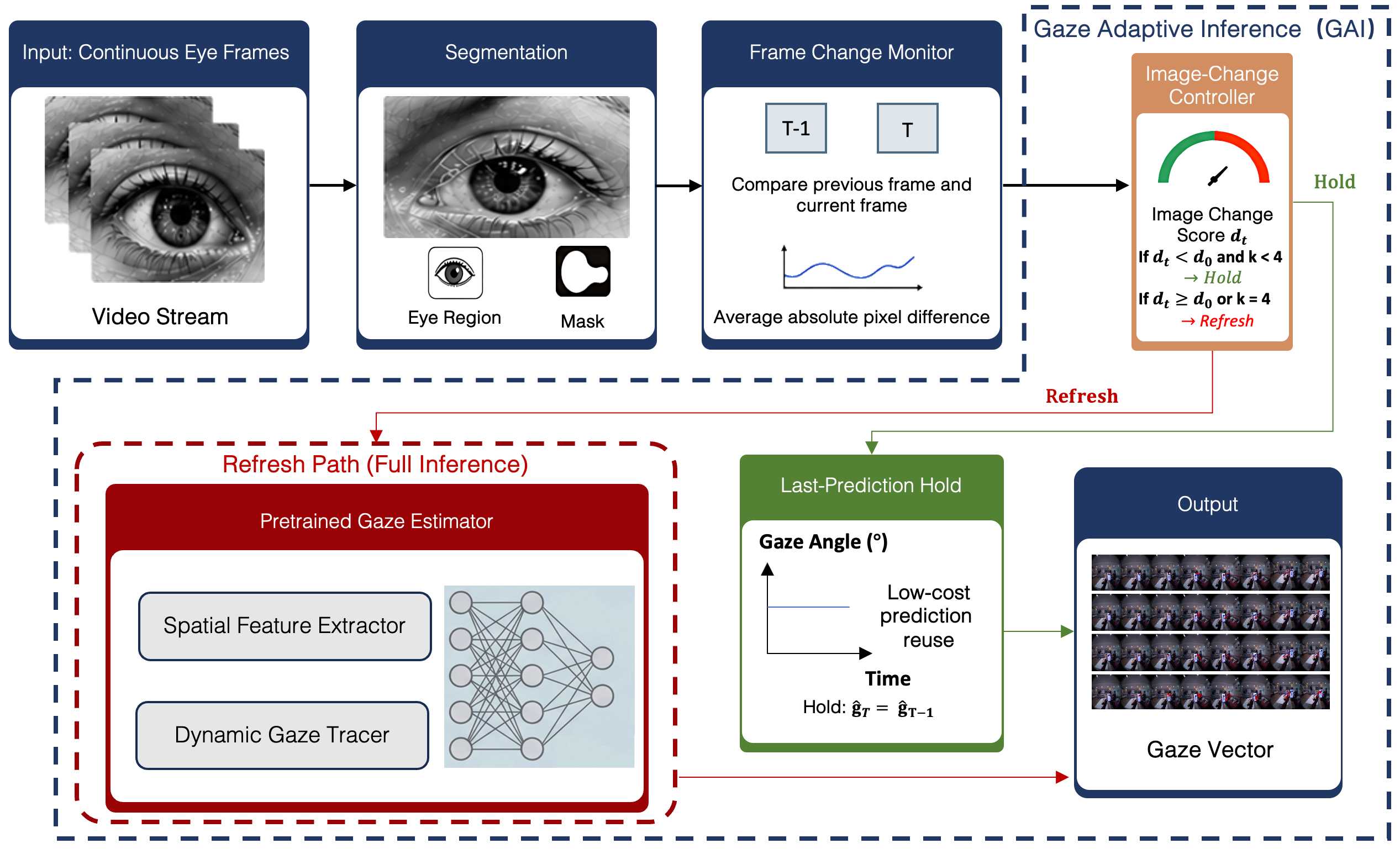}
\caption{Overview of image-change-based Gaze Adaptive Inference (GAI).
Consecutive segmentation frames are compared using a low-cost image-change
score. Small changes trigger last-prediction hold, whereas large changes or
the periodic-refresh condition trigger full DGT inference. The causal router
operates solely on the existing segmentation stream and internal state,
requiring no additional sensing or learned routing model.}
\label{fig:adaptive_framework}
\end{figure*}

To improve the physiological plausibility of gaze predictions under degraded
spatial and temporal sensing conditions, we introduce Physiology-Informed
Regularization (PIR). PIR contains two complementary constraints: a gaze-range constraint and an angular-velocity constraint.

Let $\hat{\mathbf{g}}_T\in\mathbb{R}^{3}$ and
$\mathbf{g}_T\in\mathbb{R}^{3}$ denote the predicted and ground-truth gaze
vectors at time $T$, respectively. We define the normalized prediction as

\begin{equation}
\tilde{\mathbf{g}}_T
=
\frac{\hat{\mathbf{g}}_T}
{\max\!\left(\|\hat{\mathbf{g}}_T\|_2,\epsilon\right)},
\end{equation}

where $\epsilon$ is a small constant for numerical stability. For two
nonzero vectors $\mathbf{a}$ and $\mathbf{b}$, their angular distance in
degrees is defined as

\begin{equation}
\angle_{\mathrm{deg}}(\mathbf{a},\mathbf{b})
=
\frac{180}{\pi}
\arccos\!\left(
\operatorname{clip}\!\left(
\frac{\mathbf{a}^{\mathsf T}\mathbf{b}}
{\|\mathbf{a}\|_2\|\mathbf{b}\|_2},
-1+\epsilon,\,
1-\epsilon
\right)
\right).
\label{eq:angular_distance}
\end{equation}

All angular thresholds and angular losses below are expressed in degrees.
Using $[z]_+=\max(0,z)$, the implemented per-sample training objective is

\begin{equation}
\begin{aligned}
\mathcal{L}_{\mathrm{total}}
={}&
\frac{1}{3}
\left\|
\hat{\mathbf{g}}_T-\mathbf{g}_T
\right\|_2^2
+
\left(
\|\hat{\mathbf{g}}_T\|_2-1
\right)^2
\\
&+
\lambda_{\mathrm{range}}
\mathcal{L}_{\mathrm{range}}
+
\lambda_{\mathrm{vel}}
\mathcal{L}_{\mathrm{vel}} .
\end{aligned}
\label{eq:pir_loss}
\end{equation}

The first term is the three-dimensional gaze regression loss. The second term
encourages the predicted gaze vector to have unit norm. The remaining terms
penalize predictions that violate the gaze-range and angular-velocity bounds,
respectively. The reported training loss is obtained by averaging
Eq.~(\ref{eq:pir_loss}) over the mini-batch.

\paragraph{Gaze-Range Constraint.}

Let $\mathbf{e}_z=[0,0,1]^{\mathsf T}$ denote the forward optical-axis
direction under the coordinate convention used by the dataset. The off-axis
angle of the current prediction is

\begin{equation}
\theta_T^{\mathrm{off}}
=
\angle_{\mathrm{deg}}
\left(
\tilde{\mathbf{g}}_T,\mathbf{e}_z
\right).
\end{equation}

Predictions outside the adopted $40^\circ$ operating range are penalized by
the squared hinge loss

\begin{equation}
\mathcal{L}_{\mathrm{range}}
=
\left[
\theta_T^{\mathrm{off}}-\theta_{\max}^{\mathrm{range}}
\right]_+^2,
\qquad
\theta_{\max}^{\mathrm{range}}=40^\circ.
\label{eq:range_constraint}
\end{equation}

Because this constraint is computed directly from the normalized
three-dimensional prediction, it provides a unified measure of gaze
eccentricity relative to the forward optical axis.

\paragraph{Angular-Velocity Constraint.}

To discourage implausibly abrupt changes between consecutive sampled gaze
predictions, we compute

\begin{equation}
\Delta\theta_T
=
\angle_{\mathrm{deg}}
\left(
\tilde{\mathbf{g}}_{T-1},
\tilde{\mathbf{g}}_T
\right).
\end{equation}

Let $f_{\mathrm{eff}}$ denote the effective input frame rate after temporal
subsampling. Given the adopted maximum angular velocity
$v_{\max}=700^\circ/\mathrm{s}$, the maximum permitted inter-frame angular
displacement is

\begin{equation}
\theta_{\max}^{\mathrm{vel}}
=
\frac{v_{\max}}{f_{\mathrm{eff}}}
=
\frac{700^\circ/\mathrm{s}}{f_{\mathrm{eff}}}.
\label{eq:velocity_threshold}
\end{equation}

The corresponding squared hinge penalty is

\begin{equation}
\mathcal{L}_{\mathrm{vel}}
=
\left[
\Delta\theta_T-\theta_{\max}^{\mathrm{vel}}
\right]_+^2.
\label{eq:velocity_constraint}
\end{equation}

Scaling the displacement threshold by $f_{\mathrm{eff}}$ makes the constraint
consistent across different input frame rates. For example, the permitted
inter-frame displacement is approximately $11.67^\circ$ at 60 FPS and
$46.67^\circ$ at 15 FPS.

Together, the gaze-range and angular-velocity terms constrain the spatial
and temporal behavior of the predicted gaze sequence. The former limits
excessive gaze eccentricity, whereas the latter discourages inter-frame
motion exceeding the adopted oculomotor velocity bound.

\subsubsection{Two-Stage Training Strategy}

A fixed regularization strength may not provide the same balance between
physiological plausibility and data fitting throughout optimization.
We therefore apply a strong-to-weak two-stage schedule to
Eq.~(\ref{eq:pir_loss}).

\textbf{Stage 1 (Constraint-guided Training).}
For six epochs, we set
$(\lambda_{\mathrm{range}},\lambda_{\mathrm{vel}})
=(0.03,0.02)$.
The range term penalizes predictions outside the predefined gaze range,
while the velocity term suppresses angular changes exceeding the
physiological velocity limit. The stronger initial weights encourage the
model to enter a physiologically plausible prediction regime during early
optimization.

\textbf{Stage 2 (Regularization-relaxed Refinement).}
Starting from the best Stage-1 checkpoint, we train for a further nine
epochs with
$(\lambda_{\mathrm{range}},\lambda_{\mathrm{vel}})
=(0.0001,0.001)$.
Thus, the range and velocity weights are reduced by factors of $300$ and
$20$, respectively. This reduction allows the gaze-regression objective
to dominate during fine-tuning while retaining the constraints as
low-weight safeguards against implausible predictions.

As shown in Table~\ref{tab:pir_schedule_ablation}, this strong-to-weak
schedule achieves lower mean, median, and P90 errors than both fixed-strong
and fixed-weak training on average across three initialization seeds.
The schedule therefore provides a more favorable empirical balance
between early constraint-guided optimization and subsequent
regression-focused refinement.

\subsection{image-change-based Gaze Adaptive Inference}

The full DGT estimator processes an eight-frame window at every output time, even when consecutive segmentation observations contain little new information. To avoid such redundant computation, we introduce Gaze Adaptive Inference (GAI), a training-free routing strategy that determines whether the frozen DGT model should be executed or whether its most recent prediction can be reused. GAI operates solely on causal segmentation observations and internal routing state, adding neither an auxiliary sensor nor a learned routing network.

\paragraph{Image-change observation.}
Let $\mathbf{s}_T$ denote the current segmentation frame. We convert $\mathbf{s}_T$ to grayscale, resize it to $16\times16$ using area interpolation, and scale its intensities to $[0,1]$, producing $\mathbf{q}_T$. The causal frame-change score is defined as the mean absolute pixel difference between the current and previous continuous output frames:
\begin{equation}
d_T =
\frac{1}{256}
\sum_{p=1}^{256}
\left|
\mathbf{q}_T(p)-\mathbf{q}_{T-1}(p)
\right|.
\label{eq:gai_change_score}
\end{equation}
This observation is inexpensive to compute and directly measures changes in the segmentation representation already consumed by the gaze estimator. Small values of $d_T$ generally indicate that the visible eye structure remains stable, whereas larger values indicate a substantial observation change that may require an updated gaze prediction.

\paragraph{Refresh decision.}
GAI maintains the most recent DGT-generated prediction
$\hat{\mathbf{g}}^{\mathrm{last}}$ and a counter $k_{T-1}$ recording the number of consecutive held outputs immediately before time $T$. We set the maximum refresh interval to $K=5$, allowing at most $K-1=4$ consecutive holds. The refresh decision is
\begin{equation}
\begin{aligned}
r_T=\mathbf{1}\!\big[&
\hat{\mathbf{g}}^{\mathrm{last}}\text{ is unavailable}
\ \lor\ d_T\ge d_0\\[-2pt]
&\lor\ k_{T-1}\ge K-1
\big],
\end{aligned}
\label{eq:gai_router}
\end{equation}
where $r_T=1$ requests full DGT execution and $r_T=0$ selects the low-cost hold path. The first condition initializes the prediction state, the second condition provides content-dependent emergency refresh, and the third condition enforces periodic refresh to bound prediction staleness.

\paragraph{Prediction and state update.}
The routed gaze output is
\begin{equation}
\hat{\mathbf{g}}_T =
\begin{cases}
f_{\mathrm{DGT}}
\left(\mathbf{s}_{T-7:T}\right),
& r_T=1, \\[2pt]
\hat{\mathbf{g}}^{\mathrm{last}},
& r_T=0,
\end{cases}
\label{eq:gai_output}
\end{equation}
and the hold counter is updated as
\begin{equation}
k_T =
\begin{cases}
0, & r_T=1,\\
k_{T-1}+1, & r_T=0.
\end{cases}
\label{eq:gai_counter}
\end{equation}
After a refresh,
$\hat{\mathbf{g}}^{\mathrm{last}}\leftarrow
\hat{\mathbf{g}}_T$.
Otherwise, the previous DGT prediction is reused directly, implementing an efficient last-value hold path.

Importantly, the causal observation history continues to advance during held outputs: the current segmentation frame is read, its image-change score is evaluated, and it is retained in the temporal input history. Consequently, every refresh evaluates the most recent eight-frame window while the hold path bypasses expensive DGT feature extraction and temporal regression.

The threshold $d_0$ is selected from the $0.90$, $0.92$, $0.95$, and $0.98$ quantiles of the inner-validation frame-change distribution and frozen before held-out evaluation. Router state is reset at stream, subject, segment, and frame-continuity boundaries; further details are provided in the supplementary material, Sec.~S3, and Figure~\ref{fig:adaptive_framework} summarizes the two-path inference procedure.

\section{Evaluation}
\begin{table*}[t!]
\centering
\small
\setlength{\tabcolsep}{3pt}
\begin{tabularx}{\linewidth}{c|CCC|CCC|CCC|CCC}
\toprule
\textbf{Model}
& \multicolumn{3}{c|}{\textbf{HR-HF (n=31680)}}
& \multicolumn{3}{c|}{\textbf{HR-LF (n=29206)}}
& \multicolumn{3}{c|}{\textbf{LR-HF (n=31680)}}
& \multicolumn{3}{c}{\textbf{LR-LF (n=29206)}} \\
\cmidrule(lr){2-4} \cmidrule(lr){5-7} \cmidrule(lr){8-10} \cmidrule(lr){11-13}
& Mean & Median & P90 & Mean & Median & P90 & Mean & Median & P90 & Mean & Median & P90 \\
\midrule
iTracker-inspired & 1.215 & 1.037 & 2.181 & 1.269 & 1.019 & 2.389 & 1.721 & 1.453 & 3.194 & 1.868 & 1.539 & 3.439 \\
L2CS-inspired & 1.340 & 1.182 & 2.275 & 1.333 & 1.161 & 2.442 & 1.859 & 1.606 & 3.348 & 2.361 & 2.054 & 4.303 \\
MobileNetV2-reg. & 5.011 & 3.580 & 11.558 & 4.818 & 3.486 & 10.923 & 4.406 & 3.707 & 8.280 & 9.081 & 7.253 & 19.092 \\
\textbf{ResNet18-GRU (Ours)} & \textbf{0.742} & \textbf{0.590} & \textbf{1.287} & \textbf{0.624} & \textbf{0.534} & \textbf{1.059} & \textbf{0.986} & \textbf{0.812} & \textbf{1.716} & \textbf{0.712} & \textbf{0.607} & \textbf{1.239} \\
\bottomrule
\end{tabularx}
\caption{Angular error across four degraded-input settings (degrees). All task-adapted comparison models are trained with the same input representation and evaluation split.}
\label{tab:main_results_summary}
\end{table*}

\begin{table*}[t!]
\centering
\small
\setlength{\tabcolsep}{5pt}
\begin{tabular}{lcccccc}
\toprule
\textbf{Strategy}
& \textbf{$\lambda_{\mathrm{range}}$}
& \textbf{$\lambda_{\mathrm{vel}}$}
& \textbf{Mean ($^\circ$)}
& \textbf{Median ($^\circ$)}
& \textbf{P90 ($^\circ$)}
& \textbf{Improvement} \\
\midrule
No Constraint
& 0
& 0
& $1.064 \pm 0.054$
& $0.843 \pm 0.062$
& $1.707 \pm 0.087$
& Baseline \\

Fixed Weak
& 0.0001
& 0.001
& $1.081 \pm 0.151$
& $0.873 \pm 0.167$
& $1.680 \pm 0.174$
& $-1.62\%$ \\

Fixed Strong
& 0.03
& 0.02
& $1.041 \pm 0.090$
& $0.832 \pm 0.109$
& $1.603 \pm 0.086$
& $+2.14\%$ \\

\textbf{Two-Stage (Ours)}
& $\mathbf{0.03 \rightarrow 0.0001}$
& $\mathbf{0.02 \rightarrow 0.001}$
& $\mathbf{1.018 \pm 0.056}$
& $\mathbf{0.808 \pm 0.073}$
& $\mathbf{1.582 \pm 0.039}$
& $\mathbf{+4.30\%}$ \\
\bottomrule
\end{tabular}

\caption{Matched PIR training-schedule ablation on the LR--LF
configuration. Results report mean $\pm$ standard deviation over three
initialization seeds. All rows use the same subject-disjoint split,
training windows, initialization within each seed, optimization protocol,
and 29,206 matched test windows. Improvement is computed from mean angular
error relative to the no-constraint baseline; positive values indicate
lower error.}

\label{tab:pir_schedule_ablation}
\end{table*}

\subsection{Experimental Protocols}

\paragraph{Dataset and metrics.}
Experiments use a 34-subject AR subset of TEyeD~\cite{Fuhl2021TEyeD}, with segmentation-based eye representations as inputs and normalized 3D gaze vectors as targets. Invalid frames are removed. Specific data split is in the supplementary material, Sec.~S5.Angular error is the angle between predicted and ground-truth gaze vectors; we report pooled mean, median, and 90th percentile (P90). The evaluation is organized into four complementary protocols covering multi-configuration accuracy, PIR training ablation, unified GAI analysis, and Raspberry Pi~5 deployment, each using the checkpoint and sampling design appropriate to its research question.

\paragraph{Protocol A: four-configuration accuracy.}
Table~\ref{tab:main_results_summary} evaluates frozen final checkpoints under HR-HF ($240\times240$, 60\,FPS), HR-LF ($240\times240$, 15\,FPS), LR-HF ($128\times128$, 60\,FPS), and LR-LF ($128\times128$, 15\,FPS). The 15-FPS streams sample every fourth source frame. Each DGT input contains eight frames and predicts the last-frame gaze; the reported $n$ values denote overlapping output windows.

The task-adapted comparison models comprise an iTracker-inspired ResNet18 adaptation~\cite{Krafka2016EyeTracking}, an L2CS-inspired direct-vector regression adaptation~\cite{Abdelrahman2022L2CSNet}, and a MobileNetV2 gaze-regression baseline~\cite{Sandler2018MobileNetV2}. They use the same single segmentation stream and evaluation split as our estimator.

\paragraph{Protocol B: PIR training ablation.}
Table~\ref{tab:pir_schedule_ablation} reports independently trained, internally controlled runs that differ only in the PIR weight schedule, directly isolating the effect of no constraint, fixed weak, fixed strong, and two-stage training.

\paragraph{Protocol C: unified GAI evaluation.}
Table~\ref{tab:adaptive_ablation} uses HR-LF and six checkpoint-unseen SIDs in nested leave-one-subject-out evaluation. For each outer fold, frame-change thresholds are selected on the other five subjects before the held-out cache is evaluated. All methods share the same 51,048 outputs and reset boundaries. The fixed-$k=5$ baseline refreshes once every five outputs; image-change-based GAI uses the same maximum hold length but additionally triggers emergency refreshes from the causal frame-change score.

\paragraph{Protocol D: Raspberry Pi~5 latency.}
We deploy a partial-INT8-QDQ ResNet encoder with an FP16 GRU/head and FP32 interfaces, while the single-frame baselines use FP32 ONNX. Each method is evaluated over five runs on the same 300 continuous HR-LF outputs using four intra-op threads. Post-segmentation latency includes image decoding, preprocessing, ONNX inference, gaze output, and DGT/GAI cache maintenance and routing. Further details are provided in the supplementary material, Sec.~S4.

\subsection{Quantitative Results}
\paragraph{Accuracy under degraded sensing.}
Table~\ref{tab:main_results_summary} shows that our estimator has the lowest mean, median, and P90 error in all four settings. Under LR-LF, its 0.712$^\circ$ mean is 61.9\% lower than the strongest controlled baseline, indicating that temporal context and the two-stage training strategy remain effective when both spatial and temporal sampling are reduced.

\begin{figure}[ht]
    \centering
    \includegraphics[width=\linewidth]{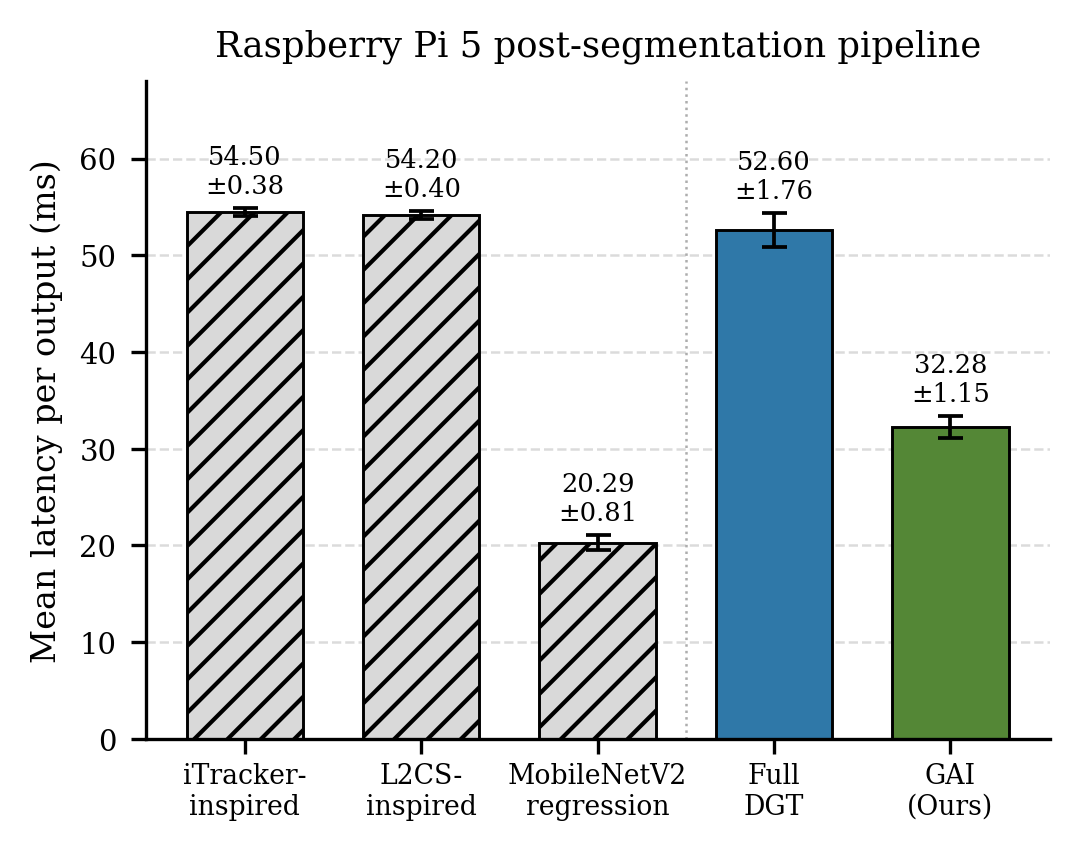}
    \caption{Raspberry Pi~5 post-segmentation latency at $240\times240$ and 15\,FPS (mean $\pm$ sample SD, five runs). GAI reduces Full DGT latency by 38.63\% ($1.63\times$) and is about 40\% faster than the two ResNet18 adaptations. MobileNetV2 is faster but substantially less accurate in Table~\ref{tab:main_results_summary}. Baselines use FP32 ONNX; DGT uses its mixed-precision deployment.}
    \label{fig:processing_latency}
\end{figure}

\paragraph{On-device latency.}
Figure~\ref{fig:processing_latency} reports $52.60\pm1.76$\,ms for full inference and $32.28\pm1.15$\,ms for GAI, a 38.63\% reduction and $1.63\times$ speedup. GAI is also 40.76\% faster than the iTracker-inspired adaptation ($54.50\pm0.38$\,ms) and 40.44\% faster than the L2CS-inspired adaptation ($54.20\pm0.40$\,ms). Although MobileNetV2 has lower latency ($20.29\pm0.81$\,ms), it exhibits substantially larger gaze error in every Table~\ref{tab:main_results_summary} setting. These results show that GAI provides a favorable accuracy--latency
trade-off among the evaluated deployment implementations. Compression, memory, and tail latency are detailed in the supplementary material, Sec.~S3.

\paragraph{Physiology-informed training.}
Under the matched PIR protocol, Table~\ref{tab:pir_schedule_ablation}
shows that the two-stage strong-to-weak schedule achieves the lowest mean,
median, and P90 angular errors among the evaluated training schedules.
Across three initialization seeds, it reduces the mean error from
$1.064^\circ$ to $1.018^\circ$ (4.30\%), while also exhibiting lower
cross-seed variability than either fixed schedule. These results support
using stronger physiology-informed regularization during early training,
followed by weaker regularization during fine-tuning to better balance
physical plausibility and data adaptation.

\paragraph{Temporal context.}
DGT reduces mean error by 32.7\% relative to single-frame prediction at $T=8$. The sequence-length experiment and its separate protocol are provided in the supplementary material, Sec.~S2.

\paragraph{Adaptive inference.}
As shown in Table~\ref{tab:adaptive_ablation}, image-change-based GAI executes DGT for 21.62\% of outputs and skips 78.38\%. Its mean error is 0.803$^\circ$, an increase of 0.112$^\circ$ over full DGT, while improving by 0.233$^\circ$ over fixed-$k=5$ hold. Thus, content-dependent emergency refresh recovers accuracy that is lost under purely periodic reuse at a similar execution budget.

\begin{table}[t!]
\centering
\small
\setlength{\tabcolsep}{1.5pt}
\begin{tabular}{lrrrrr}
\toprule
\textbf{Method} & \textbf{Mean} & \textbf{Med.} & \textbf{P90} & \textbf{Exec.} & \textbf{Skip} \\
\midrule
Full DGT & 0.691 & 0.564 & 1.236 & 100.00 & 0.00 \\
Fixed-$k=5$ & 1.037 & 0.629 & 1.519 & 20.77 & 79.23 \\
\textbf{Image GAI} & \textbf{0.803} & \textbf{0.629} & \textbf{1.484} & \textbf{21.62} & \textbf{78.38} \\
\bottomrule
\end{tabular}
\begin{flushleft}\small Error columns are degrees; Exec. and Skip are percentages. Thresholds are selected from the five inner subjects of each fold.\end{flushleft}
\caption{Unified HR-LF GAI evaluation using six-subject nested LOSO ($n=51{,}048$).}
\label{tab:adaptive_ablation}
\end{table}

\begin{figure*}[t!]
\centering
\setlength{\tabcolsep}{4pt}
\begin{tabular}{m{0.12\textwidth} m{0.82\textwidth}}
\centering\arraybackslash \textbf{Ours} &
\includegraphics[width=\linewidth]{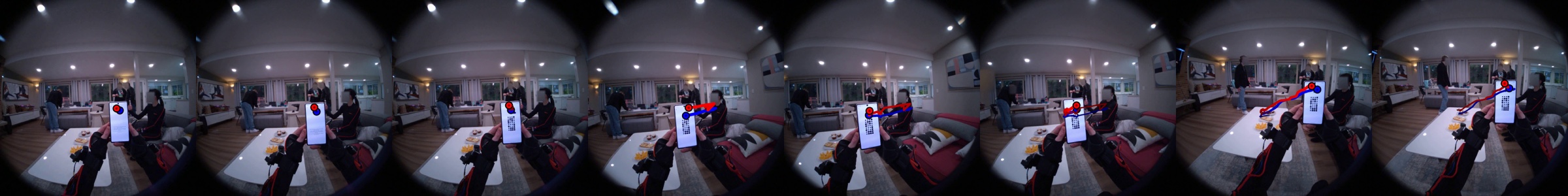} \\[2pt]
\centering\arraybackslash \textbf{iTracker-adapt.} &
\includegraphics[width=\linewidth]{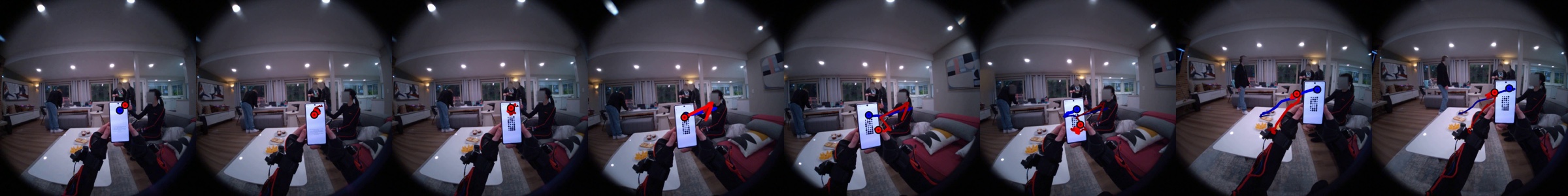} \\[2pt]
\centering\arraybackslash \textbf{L2CS-adapt.} &
\includegraphics[width=\linewidth]{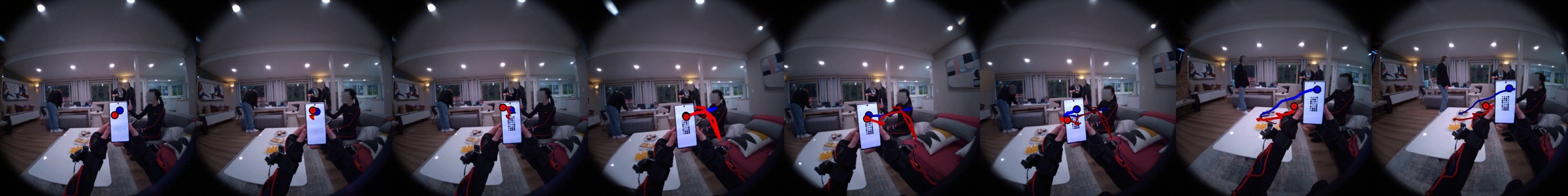} \\[2pt]
\centering\arraybackslash \textbf{MobileNetV2} &
\includegraphics[width=\linewidth]{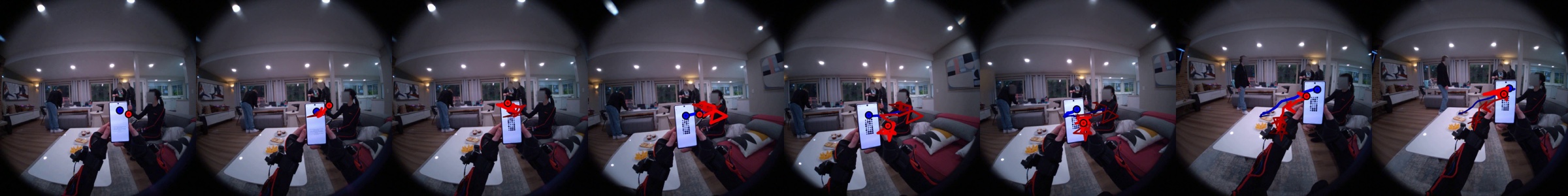}
\end{tabular}
\caption{Qualitative Nymeria comparison over eight consecutive frames (blue: reference gaze; red: prediction). The temporal model exhibits a visually smoother trajectory in this example.}
\label{fig:nymeria_comparison}
\end{figure*}

\begin{figure*}[t]
\centering
\makebox[\textwidth][c]{%
\includegraphics[width=0.125\textwidth]{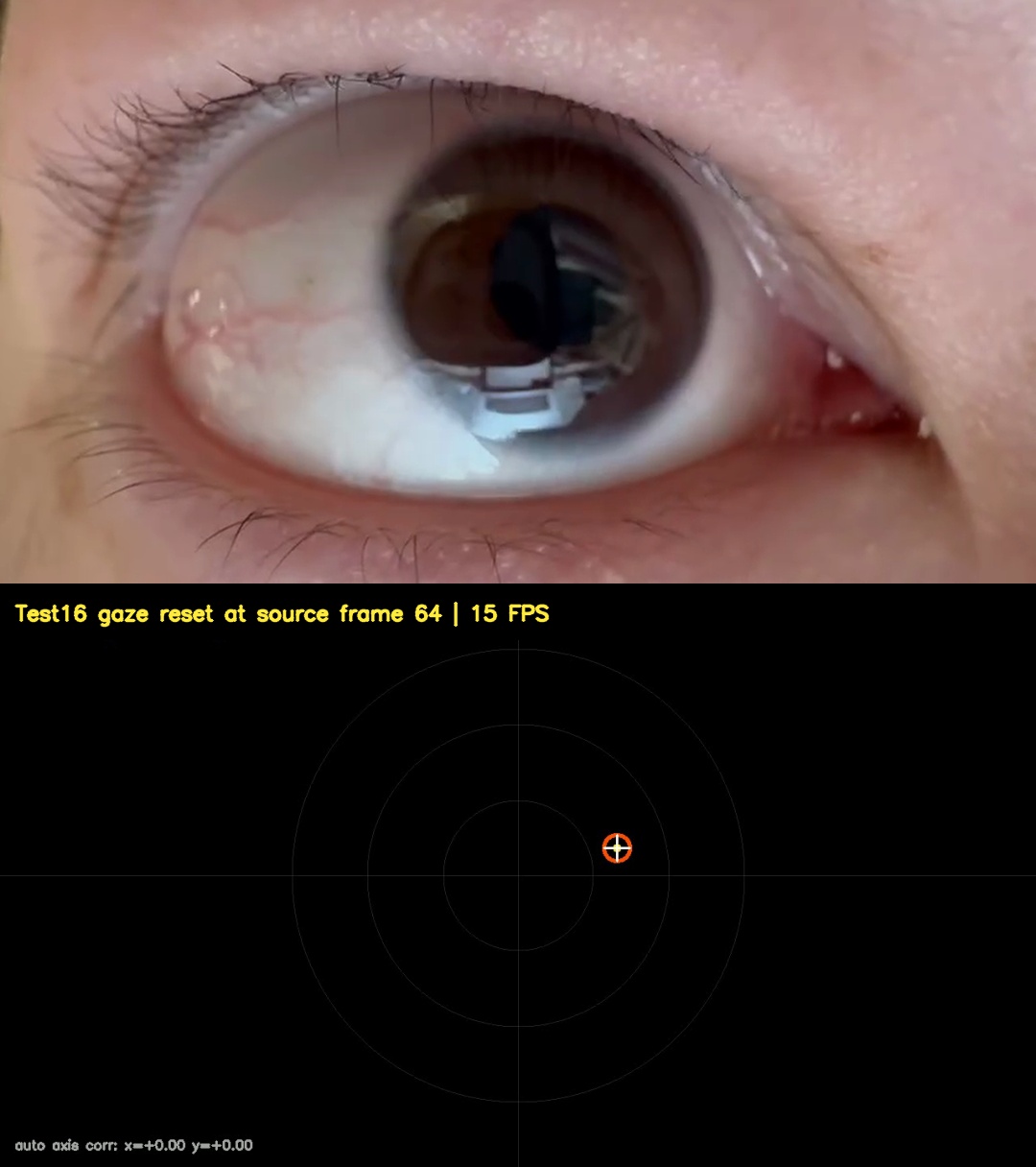}%
\includegraphics[width=0.125\textwidth]{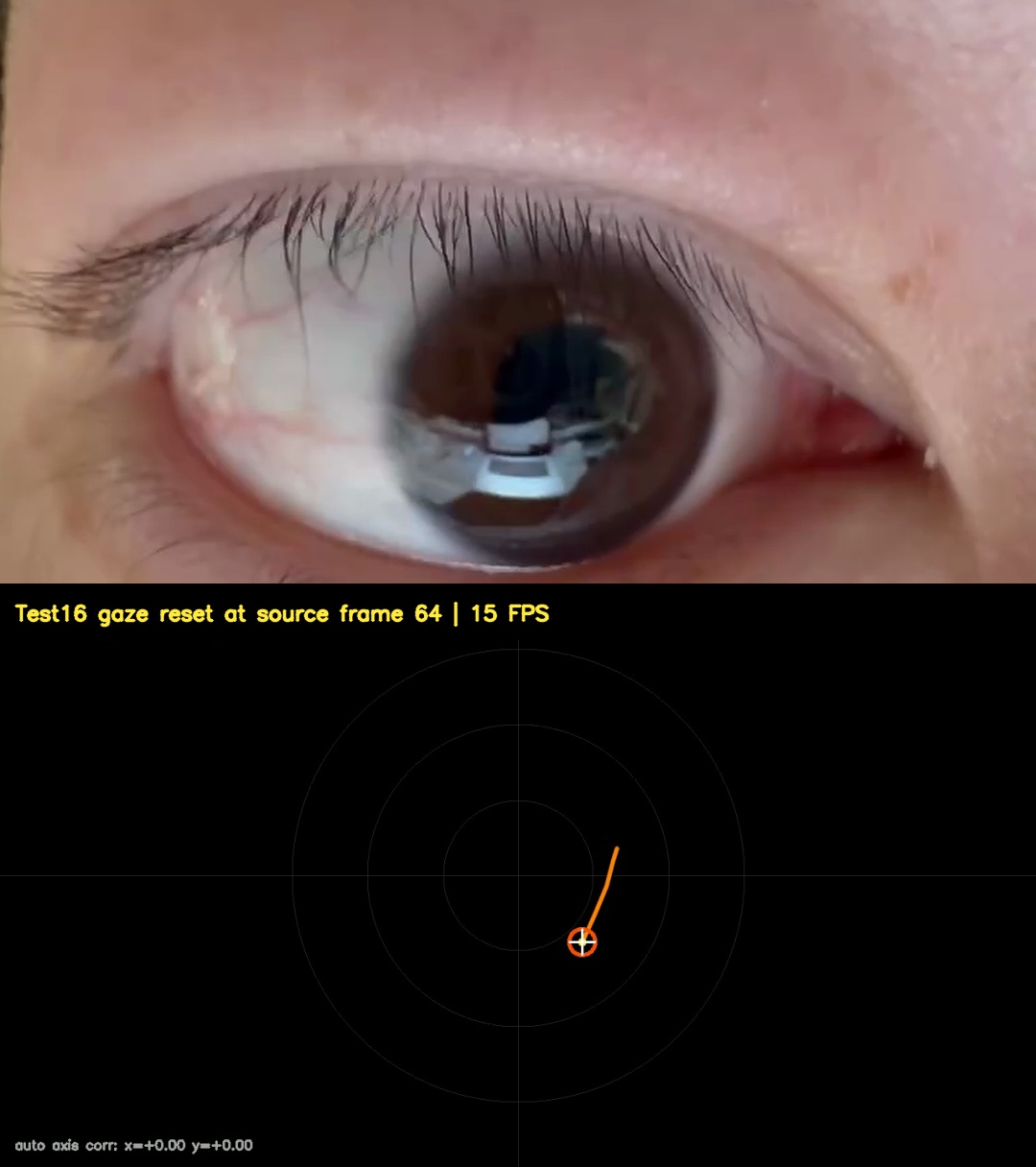}%
\includegraphics[width=0.125\textwidth]{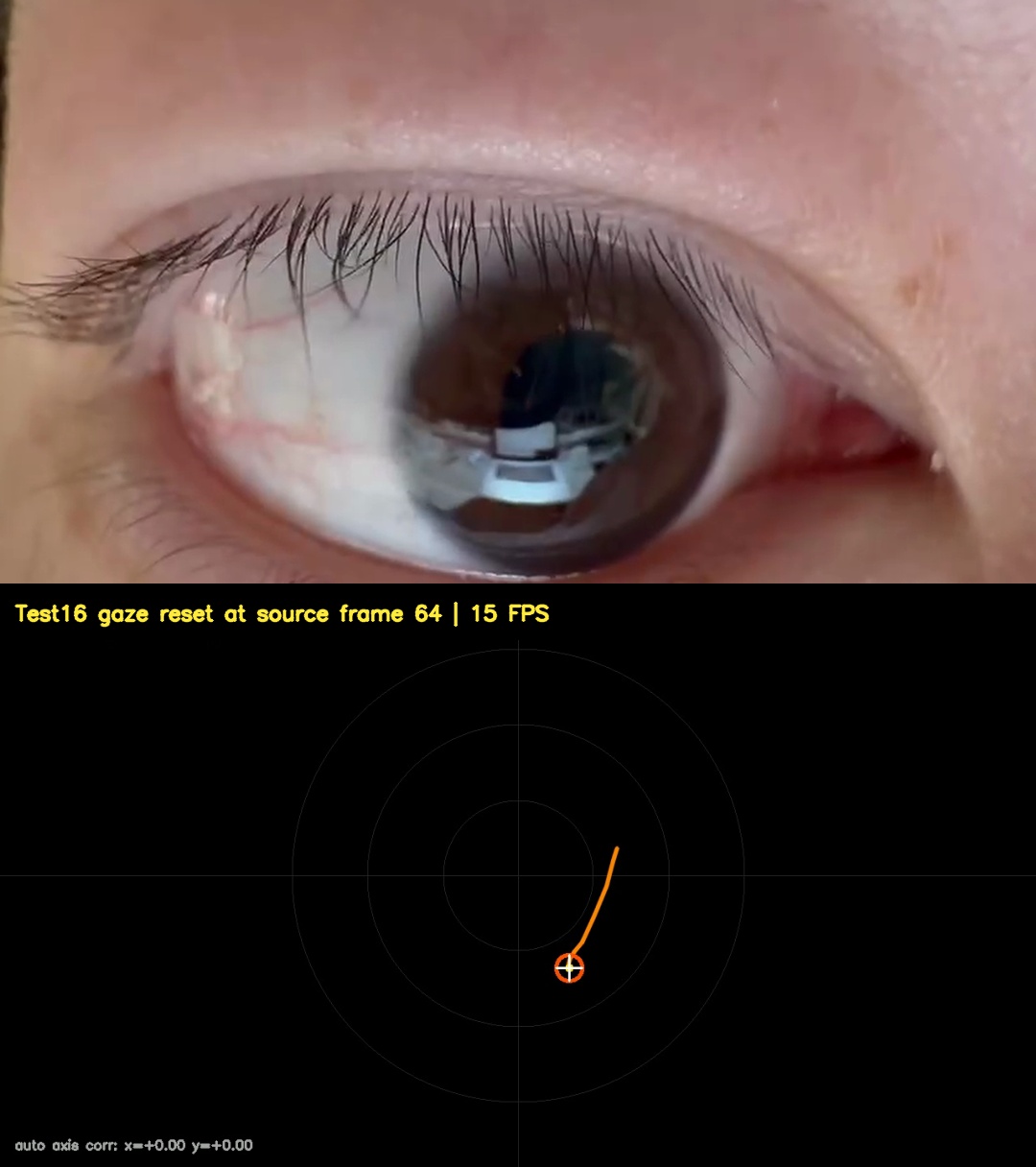}%
\includegraphics[width=0.125\textwidth]{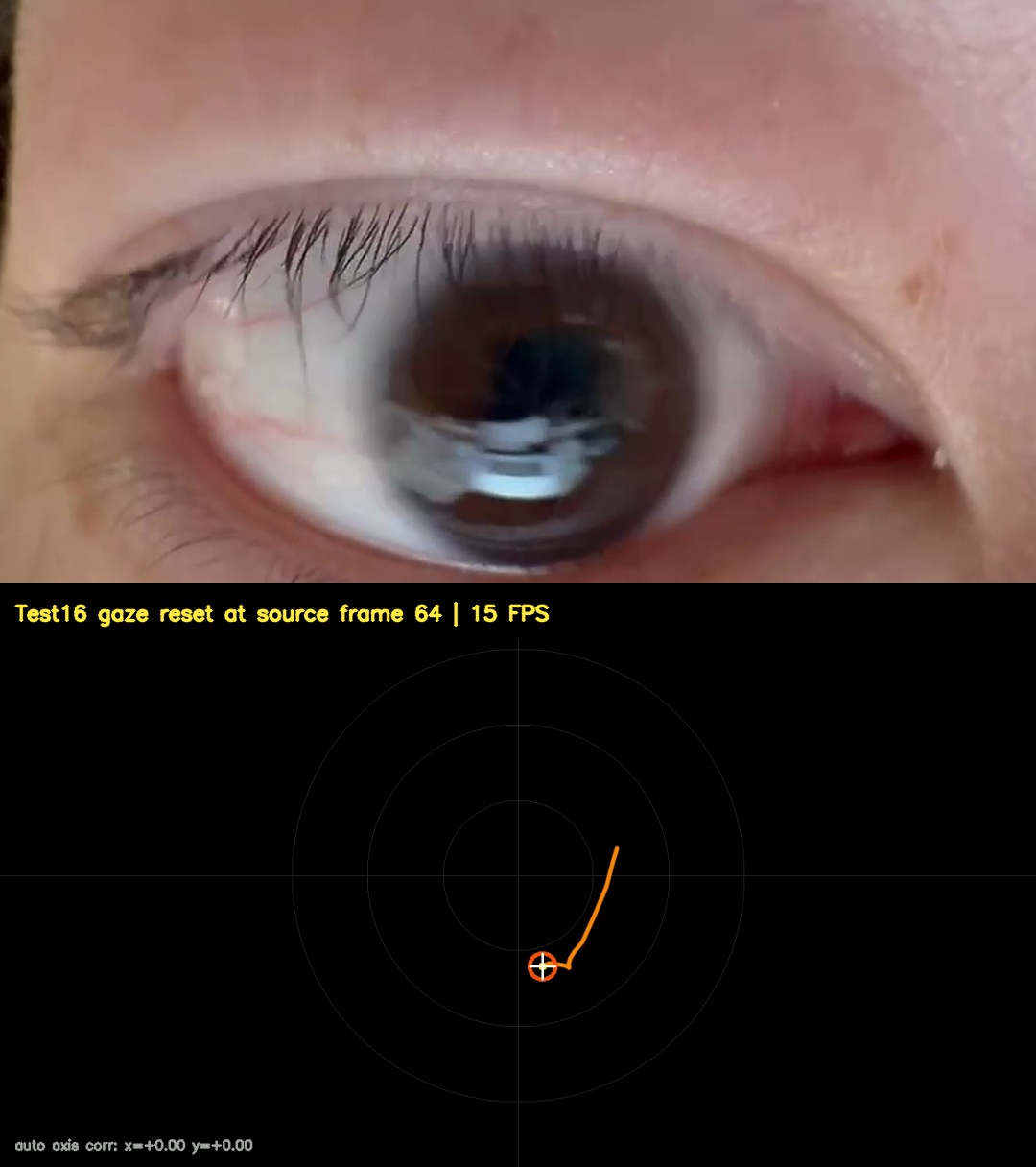}%
\includegraphics[width=0.125\textwidth]{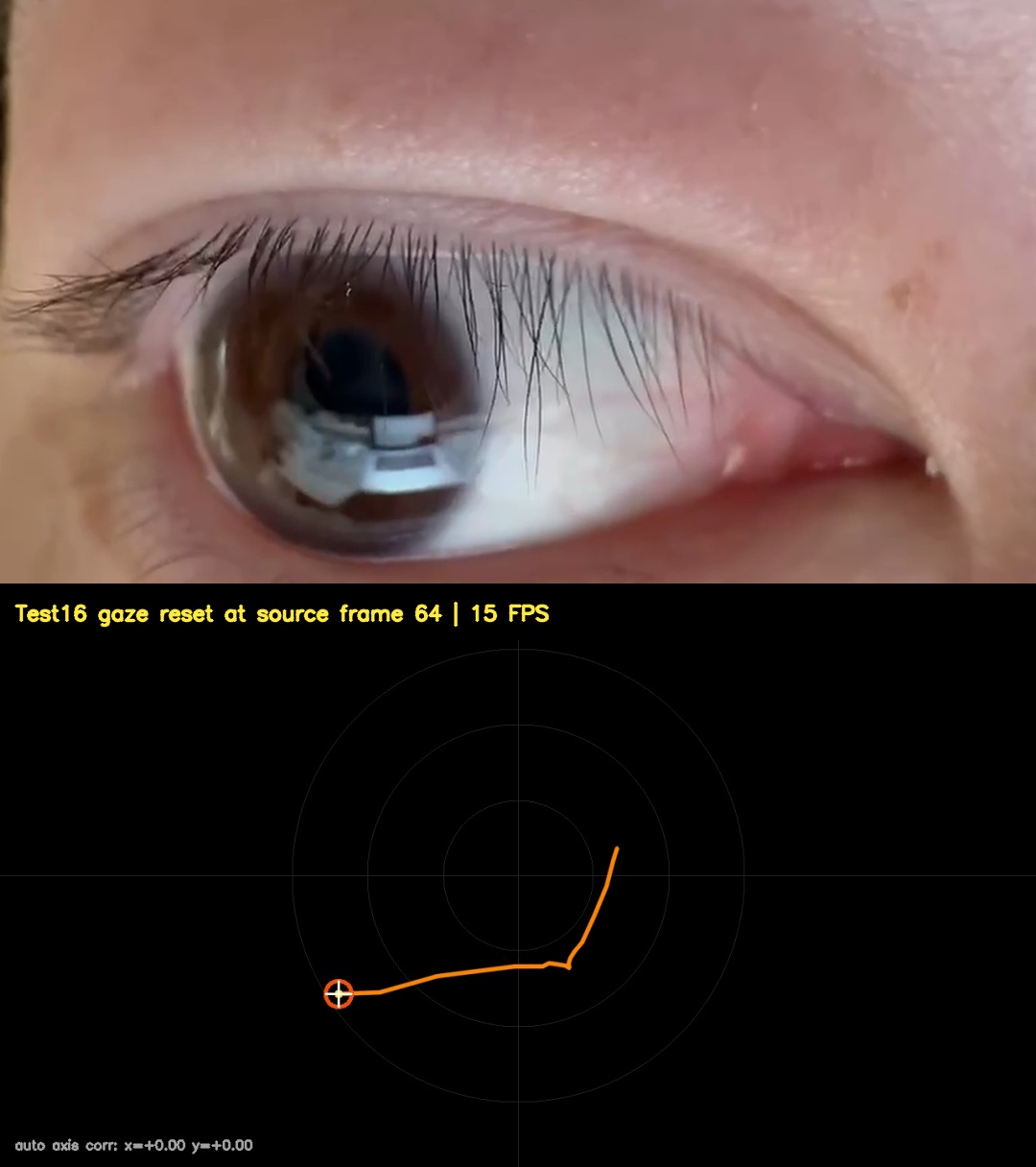}%
\includegraphics[width=0.125\textwidth]{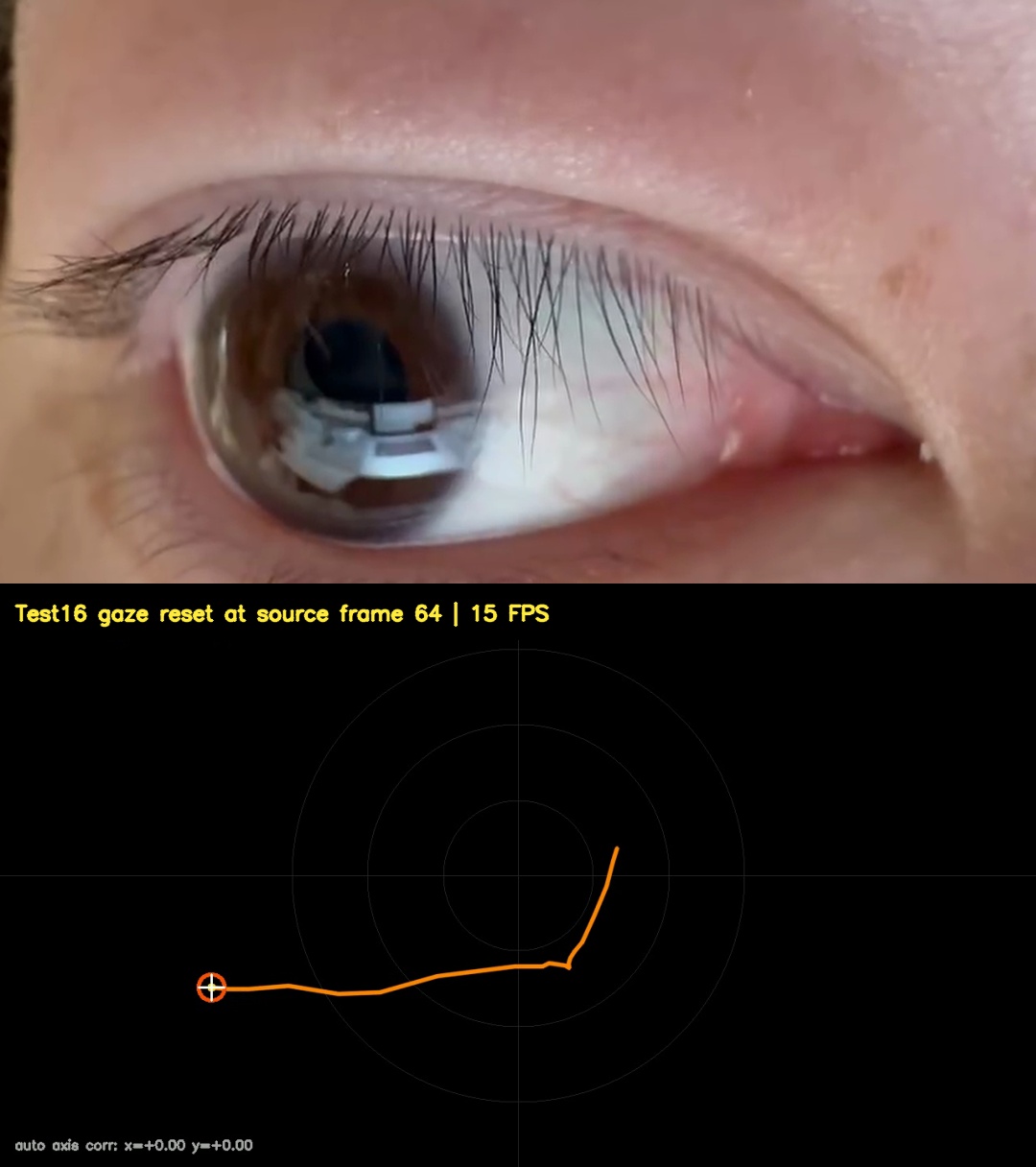}%
\includegraphics[width=0.125\textwidth]{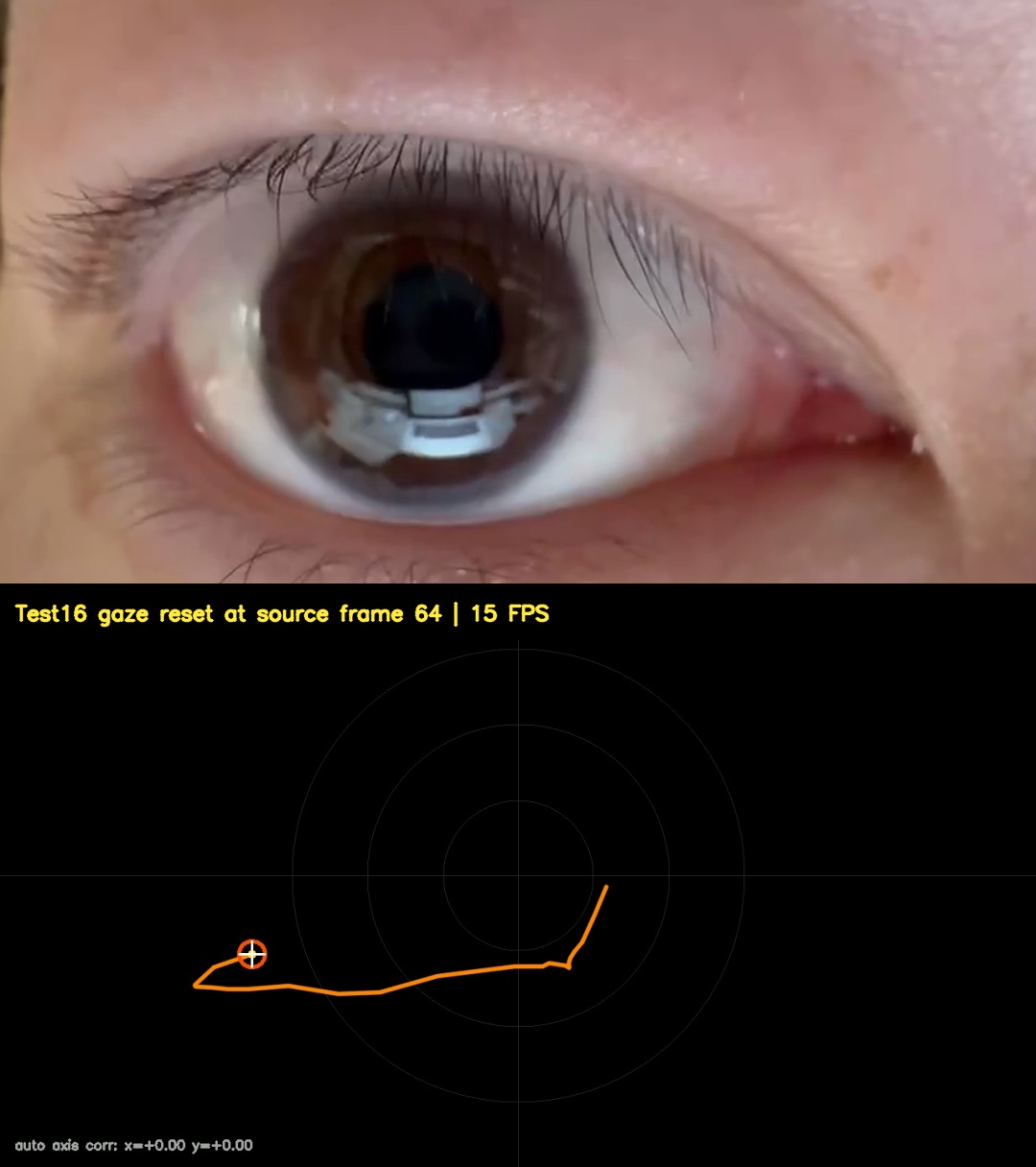}%
\includegraphics[width=0.125\textwidth]{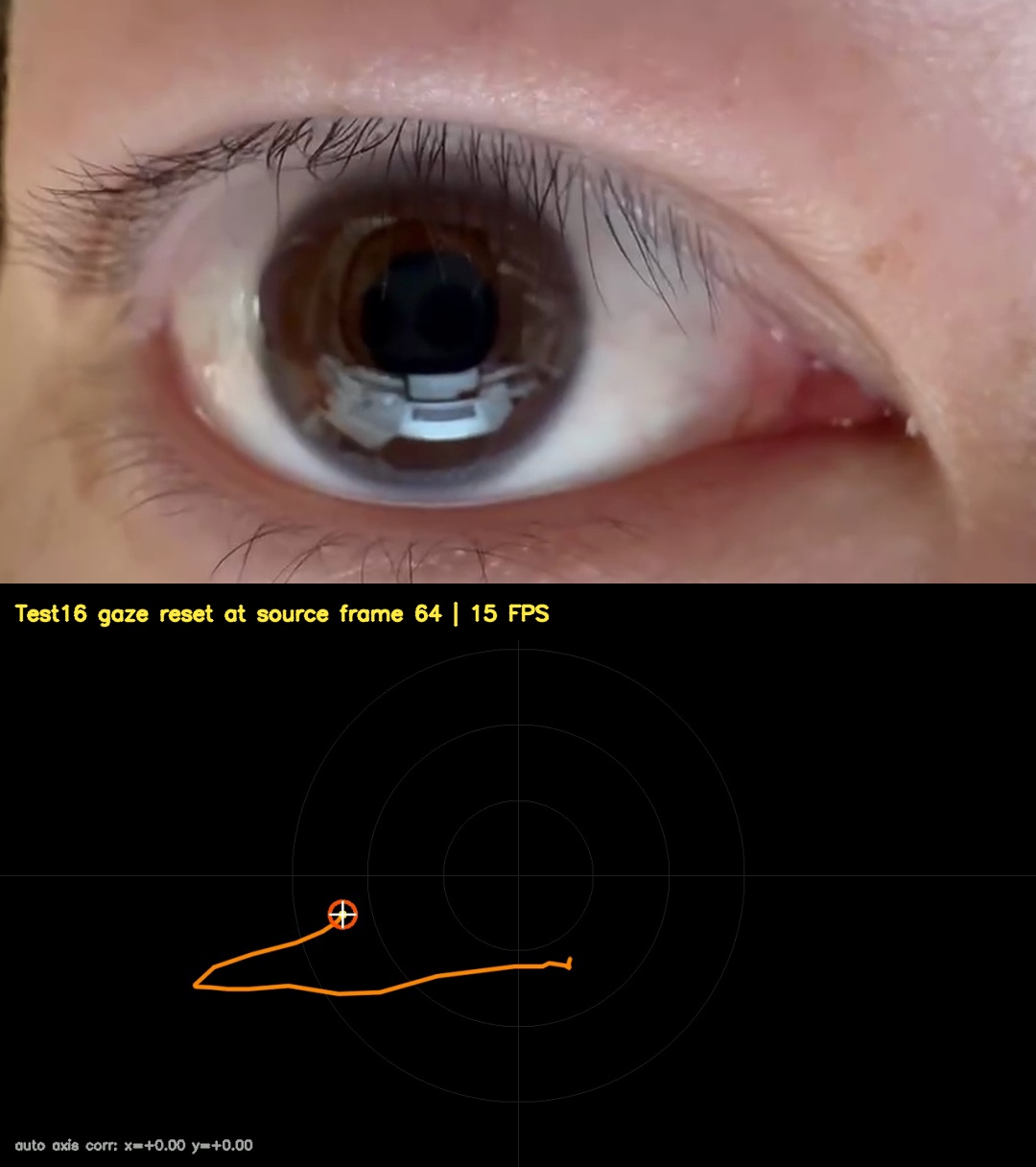}%
}
\caption{Representative predictions on smartphone-recorded eye video. The top row shows temporal changes in the cropped eye region, while the bottom row shows the corresponding predicted gaze trajectories.}
\label{fig:smartphone_sequence}
\end{figure*}
\subsection{Evaluation Beyond TEyeD}
To inspect behavior beyond controlled TEyeD, we apply the TEyeD-trained model to synchronized Nymeria eye-camera recordings and project its outputs onto calibrated egocentric scene frames. Nymeria provides natural head motion, viewpoint variation and object interaction through Project Aria devices~\cite{Ma2024Nymeria,Engel2023ProjectAria}.

As shown in Fig.~\ref{fig:nymeria_comparison}, our method produces smoother trajectories than the controlled single-frame adaptations and remains closely aligned with the reference path around the phone region despite concurrent head and scene motion. This qualitative example indicates temporally coherent behavior under
realistic egocentric motion.

\paragraph{Evaluation on smartphone-recorded eye video.}
We further evaluate the proposed estimator on close-range eye video captured with a consumer smartphone, introducing shifts in camera characteristics, illumination, viewpoint, and image quality. Figure~\ref{fig:smartphone_sequence} shows eight temporally ordered examples. The predicted gaze trajectory follows the observed horizontal pupil motion while remaining temporally coherent, indicating stable qualitative behavior under previously unseen consumer-device capture conditions. Further details are provided in the supplementary material, Sec.~S6.

\subsection{Discussion and Deployment Implications}

The results demonstrate three complementary advantages. First, temporal modeling improves gaze accuracy when spatial resolution and sampling frequency are reduced. Second, the two-stage physiological strategy provides effective optimization guidance while preserving final regression accuracy. Third, image-change-based GAI converts temporal redundancy into measurable deployment savings, reducing Full DGT latency by 38.63\% on Raspberry Pi~5 while retaining substantially higher accuracy than the lightweight MobileNetV2 baseline. Qualitative Nymeria and smartphone-video case studies further indicate temporally coherent behavior under dataset and device shifts.

\section{Conclusion}

We presented a Temporal--Physiological Gaze Tracking Model for resource-constrained near-eye sensing. DGT models sparse temporal cues, PIR supplies staged training guidance, and image-change-based GAI reduces redundant computation. The estimator outperforms controlled adaptations across degraded TEyeD settings. In a separate protocol, GAI retains 0.803$^\circ$ mean error while skipping 78.38\% of executions and reduces mean Pi~5 post-segmentation latency by 38.63\%. Qualitative Nymeria and smartphone-video case studies further indicate
temporally coherent behavior under dataset and device shifts.

\bibliography{bib/references-2}

\end{document}


\title{Supplementary Material: Temporal-Physiological Gaze Tracking Model under Edge Resource Constraints}
\author{%
  Shilei Huang\textsuperscript{1},
  Mingxu Zhou\textsuperscript{2},
  Yitao Jin\textsuperscript{3},
  Jialiang Liang\textsuperscript{4},
  Yuxiang Ren\textsuperscript{5}\corresponding
}
\affiliations{%
  \textsuperscript{1}University of New South Wales \qquad
  \textsuperscript{2}Tianjin University\\
  \textsuperscript{3}University of Electronic Science and Technology of China\\
  \textsuperscript{4}Xinjiang University \qquad
  \textsuperscript{5}Nanjing University%
}
\maketitle

\appendix

\section{S1. Experimental Protocol Separation}

The four quantitative protocols in the main paper address complementary research questions through protocol-specific checkpoints, subject sets, sampling procedures, and evaluation objectives. Table~\ref{tab:protocol_summary} summarizes the role and analysis focus of each protocol.

\section{S2. Additional DGT Analysis}
\begin{table}[h]
\centering
\small
\setlength{\tabcolsep}{4pt}
\begin{tabular}{ccccc}
\toprule
\textbf{$T$} & \textbf{Temporal span}
& \textbf{Mean ($^\circ$)}
& \textbf{Median ($^\circ$)}
& \textbf{P90 ($^\circ$)} \\
\midrule
1  & 0\,ms    & 2.364 & 2.105 & 4.127 \\
2  & 67\,ms   & 2.023 & 1.876 & 3.542 \\
4  & 200\,ms  & 2.331 & 2.089 & 3.891 \\
8  & 467\,ms  & 1.592 & 1.421 & 2.634 \\
16 & 1000\,ms & 1.513 & 1.356 & 2.487 \\
\bottomrule
\end{tabular}
\caption{DGT sequence-length ablation under its dedicated 15-FPS
protocol. Temporal span is measured between the first and last sampled
frames as $(T-1)/f$.}
\label{tab:sequence_length}
\end{table}
\subsection{Sequence Length}
This dedicated experiment isolates the contribution of temporal context under a controlled checkpoint and sampling protocol.

At $T=8$, mean error is 32.7\% lower than at $T=1$. Although $T=16$ achieves the lowest error in this protocol, deployment uses $T=8$ as an effective operating point that shortens the temporal window and reduces cache and recurrent-processing requirements.
\begin{table*}[t]
\centering
\small
\setlength{\tabcolsep}{5pt}
\begin{tabularx}{\linewidth}{lXXXX}
\toprule
\textbf{Protocol} & \textbf{Checkpoint and data} & \textbf{Scale} & \textbf{Purpose} & \textbf{Analysis focus} \\
\midrule
A: Four configurations & Frozen final checkpoint for each sensing configuration; recovered seed-42 test split & 31,680 HR-HF/LR-HF outputs and 29,206 HR-LF/LR-LF outputs & Accuracy under degraded spatial and temporal sensing & Multi-model accuracy comparison \\
B: PIR ablation & Independently trained checkpoints under a controlled PIR weight schedule & Dedicated internal evaluation protocol & Effect of no, fixed, and two-stage physiological constraints & PIR schedule comparison \\
C: Unified GAI & Frozen HR-LF checkpoint; six subject-disjoint evaluation SIDs; nested LOSO threshold selection & 51,048 pooled held-out outputs & Accuracy-execution trade-off of Full DGT, fixed-$k=5$, and image-change-based GAI & Methods within main-paper Table~3 \\
D: Raspberry Pi~5 & Deployed mixed-precision DGT/GAI and FP32 baseline exports & Five runs over the same 300 continuous HR-LF outputs & Post-segmentation pipeline latency & Measured deployment implementations \\
\bottomrule
\end{tabularx}
\caption{Separation of the four main-paper experimental protocols.}
\label{tab:protocol_summary}
\end{table*}
\section{S3. Unified Image-change-based GAI}

\subsection{Relation to the Main-Paper Method}

This section reports the main paper's image-change-based GAI. Its lightweight causal router operates solely on consecutive $16\times16$ grayscale segmentations, a hold counter, and the latest DGT prediction, requiring no additional sensing or learned routing network. A hold reuses the latest prediction; initialization, a validation-selected image-change threshold, or four consecutive holds triggers a refresh.

\newpage
\subsection{Nested-LOSO Protocol}

The unified HR-LF GAI experiment uses six checkpoint-unseen SIDs and 51,048 pooled outputs. For each outer fold, the other five subjects form the inner validation set. Candidate thresholds are the 0.90, 0.92, 0.95, and 0.98 quantiles of the inner-validation frame-change distribution. Candidate configurations must execute DGT for 20--22\% of inner-validation outputs, have P90 error no greater than $1.05\times$ that of fixed-$k=5$ hold, and have saccade error no worse than fixed-$k=5$. Among candidates satisfying these guards, selection minimizes mean error and then P90. The configuration is frozen before the held-out cache is opened.

State resets at stream start, subject or segment changes, and frame-gap or invalid-frame discontinuities. Ground-truth movement labels are computed only after routing for stratified analysis and are never supplied to the controller.

\subsection{Per-Subject Results}

\begin{table*}[t]
\centering
\small
\setlength{\tabcolsep}{5pt}
\begin{tabular}{lrrrrr}
\toprule
\textbf{Held-out SID} & \textbf{$n$} & \textbf{Full DGT Mean} & \textbf{Fixed-$k=5$ Mean} & \textbf{GAI Mean} & \textbf{GAI Execute} \\
\midrule
NVIDIAAR\_13\_1 & 15,302 & 0.545$^\circ$ & 0.657$^\circ$ & 0.631$^\circ$ & 20.84\% \\
NVIDIAAR\_25\_1 & 8,170  & 0.726$^\circ$ & 1.128$^\circ$ & 0.807$^\circ$ & 20.97\% \\
NVIDIAAR\_29\_1 & 8,032  & 0.547$^\circ$ & 0.841$^\circ$ & 0.647$^\circ$ & 20.87\% \\
NVIDIAAR\_36\_1 & 6,784  & 0.677$^\circ$ & 1.173$^\circ$ & 0.847$^\circ$ & 24.43\% \\
NVIDIAAR\_40\_1 & 6,004  & 0.983$^\circ$ & 1.389$^\circ$ & 1.202$^\circ$ & 22.29\% \\
NVIDIAVR\_5\_1 & 6,756  & 0.903$^\circ$ & 1.566$^\circ$ & 0.976$^\circ$ & 21.64\% \\
\midrule
\textbf{Pooled} & \textbf{51,048} & \textbf{0.691$^\circ$} & \textbf{1.037$^\circ$} & \textbf{0.803$^\circ$} & \textbf{21.62\%} \\
\bottomrule
\end{tabular}
\caption{Held-out results for the unified HR-LF nested-LOSO protocol. Execution is the percentage of outputs that invoke DGT.}
\label{tab:gai_per_subject}
\end{table*}

GAI improves over fixed-$k=5$ hold on all six held-out subjects. At the pooled level, it retains 0.803$^\circ$ mean error while executing DGT for only 21.62\% of outputs, equivalent to a 78.38\% skip rate. Subject-level execution adapts naturally to the observed amount of eye-image change.

\subsection{Image-Change and Counterfactual Hold Error}

We examine whether the causal image-change score $d_T$ is informative about
the error incurred by skipping DGT. For each non-reset output, we reconstruct
a counterfactual hold prediction by reusing the most recent DGT-generated gaze
available immediately before the current routing decision. Its angular error
against the current ground truth is the \emph{counterfactual hold error}. This
analysis does not alter the frozen router and excludes the 1,015 reset outputs,
for which no continuous preceding state is available, leaving 50,033 valid
decision points.

\begin{figure}[t]
\centering
\includegraphics[width=\linewidth]{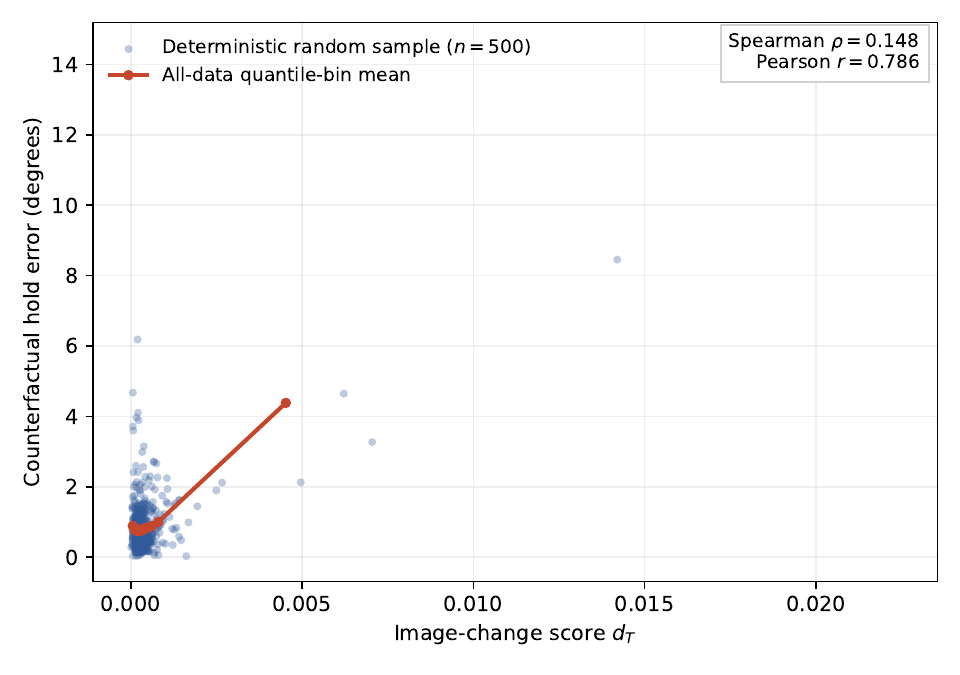}
\caption{Relationship between the causal image-change score and the angular
error that would result from holding the most recent DGT-generated prediction.
The scatter contains 500 deterministic random samples (seed 42); the red line
shows quantile-bin means over all 50,033 valid non-reset decisions. Correlation
coefficients are computed using all valid decisions, not only the displayed
sample.}
\label{fig:gai_correlation}
\end{figure}

Figure~\ref{fig:gai_correlation} shows a deterministic random sample of 500
points for visual clarity, together with quantile-bin means computed from all
50,033 points. Across all points, image change has Pearson correlation
$r=0.786$ and Spearman rank correlation $\rho=0.148$ with counterfactual hold
error. Across the six held-out subjects, the subject-macro correlations are
$r=0.753\pm0.131$ and $\rho=0.109\pm0.155$. Thus, the association is driven
primarily by the high-change, high-error tail rather than by a uniformly strong
monotonic ordering of all frames. This behavior supports $d_T$ as a low-cost
emergency-refresh signal for identifying high-risk hold failures, while not
interpreting it as a precise per-frame error predictor.

\subsection{GAI versus an Error-Aware Oracle}

\begin{figure}[t]
\centering
\includegraphics[width=\linewidth]{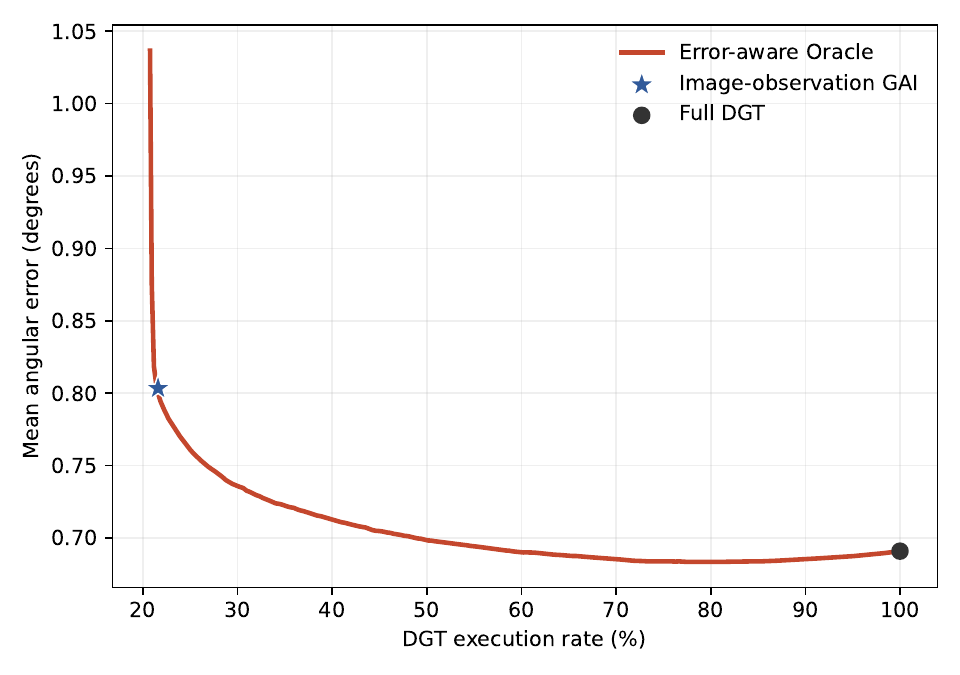}
\caption{Accuracy--execution comparison of image-change-based GAI and the
privileged error-aware Oracle over the six-subject HR--LF evaluation. The
Oracle uses ground-truth counterfactual hold error and is therefore an
unattainable analysis reference rather than a deployable routing method.}
\label{fig:gai_oracle}
\end{figure}

We further compare GAI with a privileged error-aware Oracle on the same 51,048
outputs and reset boundaries. Before each decision, the Oracle uses ground
truth to evaluate the angular error that would result from holding the most
recent executed DGT prediction. It refreshes when this counterfactual error
exceeds a swept threshold or when the common limit of four consecutive holds
is reached. Sweeping the error threshold produces the accuracy--execution
reference curve in Figure~\ref{fig:gai_oracle}. The Oracle is not deployable
and is not supplied to the GAI router; it provides a privileged reference for
the attainable value of error-aware scheduling under the same maximum-hold
rule.

Image-change-based GAI obtains $0.8033^\circ$ mean error at a 21.617\% DGT
execution rate. Linear interpolation between neighboring Oracle operating
points gives $0.7998^\circ$ at the same execution rate, leaving a mean-error
gap of only $0.0035^\circ$. Full DGT obtains $0.6909^\circ$ at 100\%
execution. The small matched-budget gap indicates that the causal image-change
router operates close to this privileged error-aware threshold reference in
the low-execution regime, despite using neither ground truth nor a learned
routing model.

\subsection{Movement-Stratified Analysis}

\begin{table*}[t]
\centering
\small
\setlength{\tabcolsep}{4pt}
\begin{tabular}{lrrrrrr}
\toprule
& \multicolumn{2}{c}{\textbf{Fixation ($n=48{,}339$)}} & \multicolumn{2}{c}{\textbf{Pursuit ($n=1{,}195$)}} & \multicolumn{2}{c}{\textbf{Saccade ($n=499$)}} \\
\cmidrule(lr){2-3}\cmidrule(lr){4-5}\cmidrule(lr){6-7}
\textbf{Method} & \textbf{Mean} & \textbf{Execute} & \textbf{Mean} & \textbf{Execute} & \textbf{Mean} & \textbf{Execute} \\
\midrule
Full DGT & 0.649$^\circ$ & 100.00\% & 1.576$^\circ$ & 100.00\% & 2.332$^\circ$ & 100.00\% \\
Fixed-$k=5$ hold & 0.882$^\circ$ & 19.31\% & 2.469$^\circ$ & 15.73\% & 12.948$^\circ$ & 12.63\% \\
Image-change-based GAI & 0.760$^\circ$ & 18.58\% & 1.870$^\circ$ & 45.27\% & 2.349$^\circ$ & 99.60\% \\
\bottomrule
\end{tabular}
\caption{Movement-stratified error and execution in the unified GAI protocol. Movement categories are assigned from ground truth after routing.}
\label{tab:gai_motion}
\end{table*}

The movement-stratified analysis contains 50,033 continuously labeled outputs. An additional 1,015 continuity-reset outputs are included in the overall 51,048-output evaluation in Table~\ref{tab:gai_per_subject} and are reported outside the velocity-based categories in Table~\ref{tab:gai_motion}.

The router spends little computation during fixation-dominated observations but refreshes on nearly all labeled saccadic frames. This post-hoc analysis demonstrates that causal image-conditioned routing allocates computation to rapid eye changes and substantially improves over fixed periodic reuse at a similar pooled execution budget.

\subsection{Fold-Specific Thresholds}

\begin{table}[t]
\centering
\small
\setlength{\tabcolsep}{4pt}
\begin{tabular}{lrr}
\toprule
\textbf{Held-out SID} & \textbf{Threshold} & \textbf{Val. Execute} \\
\midrule
NVIDIAAR\_13\_1 & 0.0031483 & 21.61\% \\
NVIDIAAR\_25\_1 & 0.0019608 & 21.79\% \\
NVIDIAAR\_29\_1 & 0.0020221 & 21.77\% \\
NVIDIAAR\_36\_1 & 0.0015931 & 21.52\% \\
NVIDIAAR\_40\_1 & 0.0019608 & 21.57\% \\
NVIDIAVR\_5\_1 & 0.0018995 & 21.67\% \\
\bottomrule
\end{tabular}
\caption{Validation-selected frame-change thresholds. All folds select quantile 0.98.}
\label{tab:gai_thresholds}
\end{table}

For Raspberry Pi~5 deployment, a threshold of 0.0017310 is frozen from the three historical validation SIDs before the Pi stream is evaluated, while the accuracy analysis retains its fold-specific nested-LOSO thresholds.

\clearpage
\section{S4. Raspberry Pi 5 Deployment}
\begin{figure*}[t]
\centering
\begin{minipage}[t]{0.32\textwidth}
    \centering
    \includegraphics[width=\linewidth]{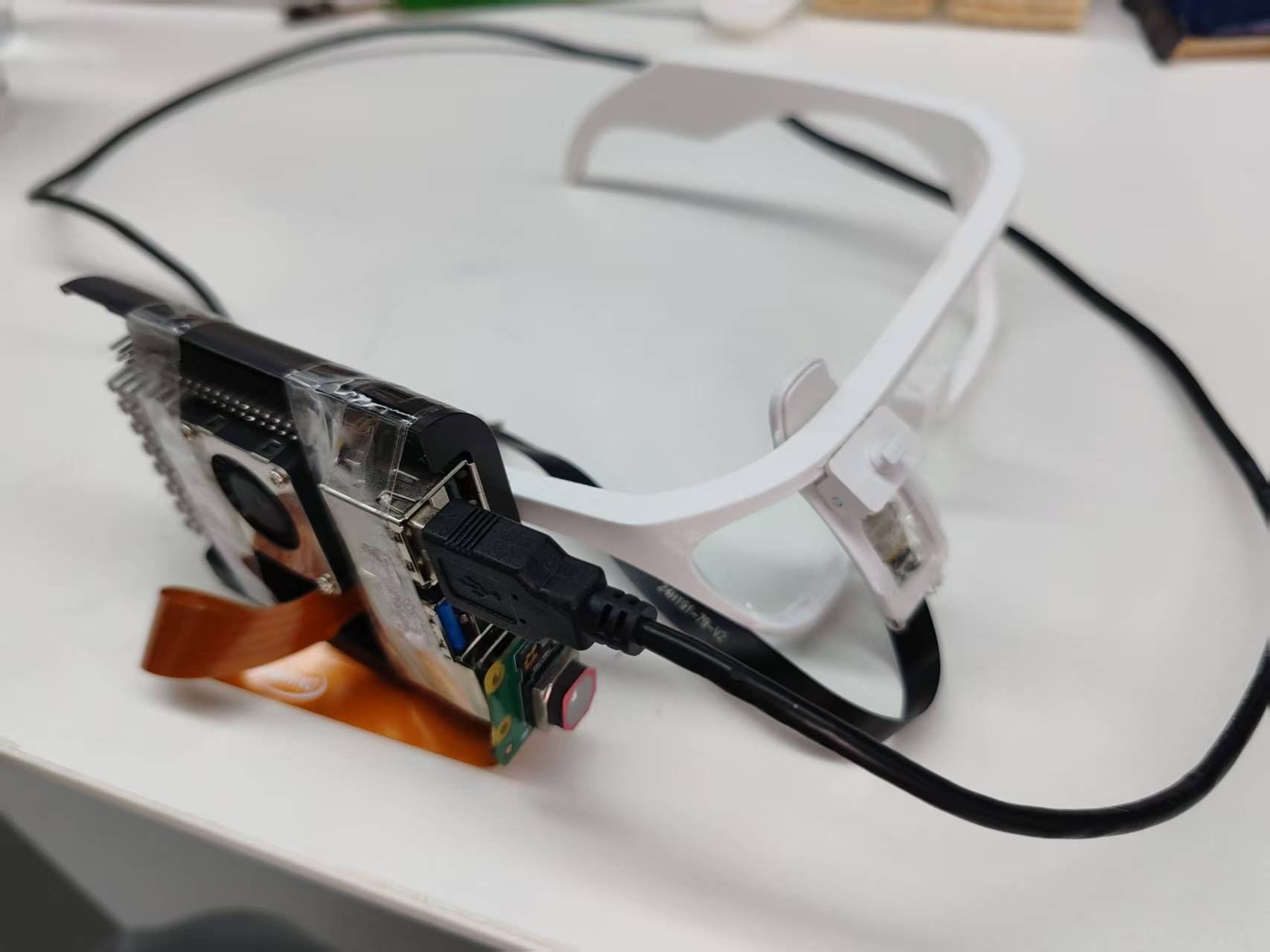}
    \small \textbf{(a)} Side view
\end{minipage}
\hfill
\begin{minipage}[t]{0.32\textwidth}
    \centering
    \includegraphics[width=\linewidth]{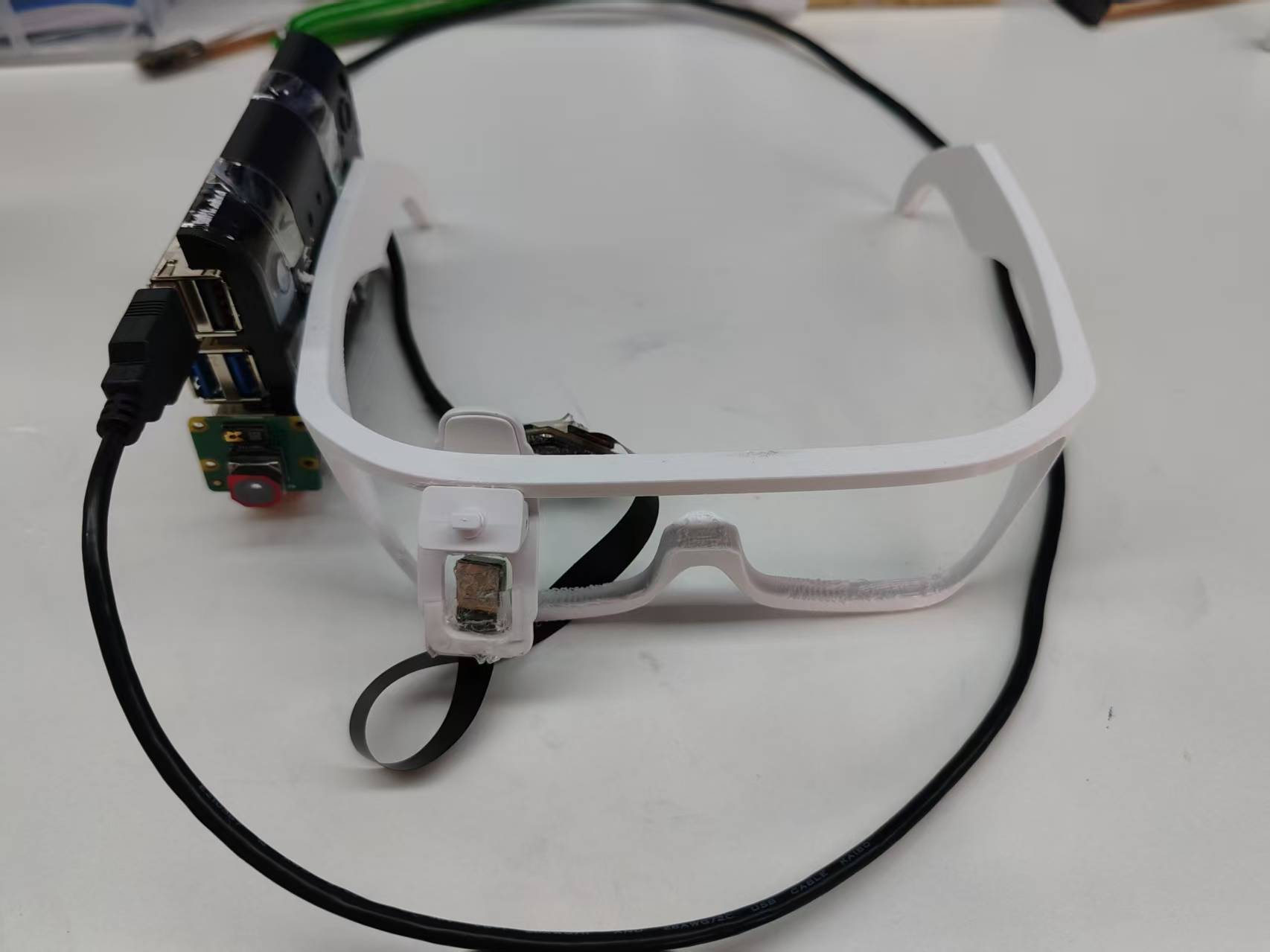}
    \small \textbf{(b)} Front view
\end{minipage}
\hfill
\begin{minipage}[t]{0.32\textwidth}
    \centering
    \includegraphics[width=\linewidth]{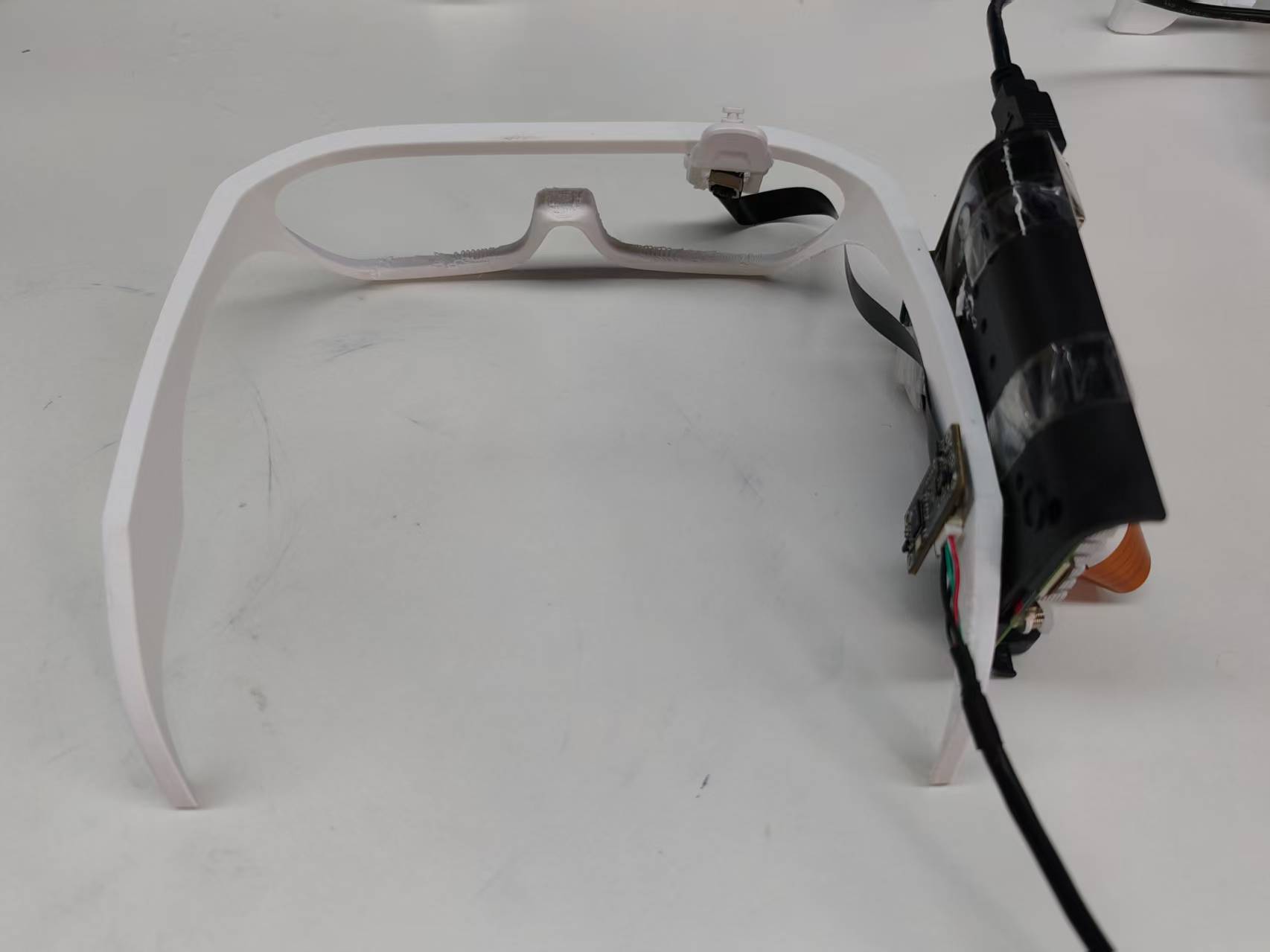}
    \small \textbf{(c)} Raspberry Pi~5 connection
\end{minipage}

\caption{Physical prototype used to illustrate the target near-eye deployment configuration. An eye-facing camera is mounted on the glasses frame and connected to an externally attached Raspberry Pi~5. The prototype separates the sensing unit from the edge-computing module, providing a practical platform for evaluating the deployed gaze-estimation pipeline.}
\label{fig:pi5_prototype}
\end{figure*}

\subsection{Five Repeated DGT and GAI Runs}

\begin{table*}[t]
\centering
\small
\setlength{\tabcolsep}{5pt}
\begin{tabular}{crrrrc}
\toprule
\textbf{Run} & \textbf{Full Mean} & \textbf{Full P95} & \textbf{GAI Mean} & \textbf{GAI P95} & \textbf{RSS after run} \\
\midrule
1 & 53.64\,ms & 67.18\,ms & 33.04\,ms & 151.29\,ms & 204.06\,MB \\
2 & 51.88\,ms & 67.27\,ms & 32.04\,ms & 148.05\,ms & 204.19\,MB \\
3 & 52.82\,ms & 72.38\,ms & 33.79\,ms & 151.36\,ms & 204.55\,MB \\
4 & 50.04\,ms & 60.91\,ms & 30.90\,ms & 145.39\,ms & 204.55\,MB \\
5 & 54.63\,ms & 74.28\,ms & 31.63\,ms & 149.38\,ms & 205.17\,MB \\
\midrule
\textbf{Mean $\pm$ SD} & \textbf{52.60$\pm$1.76\,ms} & -- & \textbf{32.28$\pm$1.15\,ms} & -- & -- \\
\bottomrule
\end{tabular}
\caption{Raspberry Pi~5 post-segmentation latency over five repeated 300-output runs. P95 is computed over outputs within each run.}
\label{tab:pi5_repeats}
\end{table*}

The 38.63\% mean-latency reduction corresponds to a $1.63\times$ speedup. Held outputs incur only the lightweight routing path, while refresh outputs process the current temporal window and update any uncached features. This execution pattern concentrates computation on image changes while substantially reducing average latency.

\subsection{Single-Frame Baselines}

\begin{table*}[t]
\centering
\small
\setlength{\tabcolsep}{7pt}
\begin{tabular}{crrr}
\toprule
\textbf{Run} & \textbf{iTracker-inspired} & \textbf{L2CS-inspired} & \textbf{MobileNetV2 regression} \\
\midrule
1 & 54.93\,ms & 53.72\,ms & 19.93\,ms \\
2 & 54.04\,ms & 54.03\,ms & 19.90\,ms \\
3 & 54.14\,ms & 54.41\,ms & 19.59\,ms \\
4 & 54.66\,ms & 54.09\,ms & 20.39\,ms \\
5 & 54.71\,ms & 54.76\,ms & 21.64\,ms \\
\midrule
\textbf{Mean $\pm$ SD} & \textbf{54.50$\pm$0.38\,ms} & \textbf{54.20$\pm$0.40\,ms} & \textbf{20.29$\pm$0.81\,ms} \\
\bottomrule
\end{tabular}
\caption{Raspberry Pi~5 mean post-segmentation latency for the three single-frame baselines over five repeated 300-output runs. Execution order is rotated across runs; the final row reports the mean and sample standard deviation of the five run means.}
\label{tab:pi5_baseline_repeats}
\end{table*}

GAI is 40.76\% faster than the iTracker-inspired adaptation and 40.44\% faster than the L2CS-inspired adaptation. MobileNetV2 has lower absolute latency, with pooled baseline P95 values of 55.56\,ms, 55.00\,ms, and 23.14\,ms for the three baselines, respectively, but its gaze error is substantially larger across every main-paper sensing configuration. Together, the results identify GAI as the strongest accuracy--efficiency operating point among the evaluated deployment alternatives.

\subsection{Physical Prototype}

Figure~\ref{fig:pi5_prototype} shows the physical near-eye prototype associated with the target deployment setting. An eye-facing camera is mounted near the lens to capture close-range eye images, while a Raspberry Pi~5 serves as the external edge-computing platform. The camera and compute unit are connected by cable rather than being fully integrated into the glasses frame. The prototype illustrates the intended sensing and deployment configuration; however, the latency measurements reported in Tables~\ref{tab:pi5_repeats} and~\ref{tab:pi5_baseline_repeats} begin from stored segmentation images and therefore exclude camera acquisition and upstream eye segmentation.

\subsection{Runtime Environment}

The runtime environment is Raspberry Pi OS on aarch64 with Python~3.13.5, ONNX Runtime~1.27.0, CPUExecutionProvider, four intra-op threads, one inter-op thread, and ten warm-up runs. The post-segmentation measurements include PNG decode, resizing and normalization, ONNX inference, and gaze-vector output. DGT/GAI additionally include frame-change routing, feature-cache maintenance, and GRU/head inference. The baseline adaptations use FP32 ONNX and the deployed DGT uses its optimized mixed-precision configuration, reflecting the actual gaze-estimation implementations used on the device.

\subsection{Compression and Quantization}

The deployed model uses a channel-pruned and distilled checkpoint. The ResNet encoder applies partial INT8 QDQ to convolutional layers in stages 2--4; the GRU/head uses FP16 weights with FP32 interfaces. The encoder is 9.1524\,MB, the GRU/head is 1.9490\,MB, and the combined model is 11.1014\,MB.

On the 13,098-clip full-test evaluation, the compressed model retains 0.7787$^\circ$ mean, 0.6768$^\circ$ median, and 1.2531$^\circ$ P90 error in an 11.1014\,MB deployment footprint. Relative to the matched FP32 PyTorch model at 0.6424$^\circ$, compression introduces a 0.1363$^\circ$ mean difference while enabling the optimized edge implementation.

\section{S5. Data Splits and Reproducibility}

The recovered seed-42 split contains 28 training, three validation, and three test SIDs. The test SIDs are NVIDIAAR\_36\_1, NVIDIAAR\_13\_1, and NVIDIAAR\_25\_1. At stride~4, the full evaluator retains 29,206 valid overlapping test windows; at stride~1 it retains 31,680. Windows do not cross detected segment boundaries, and all eight sampled frames must be valid.

The unified GAI evaluation covers six checkpoint-unseen SIDs comprising the three recovered validation SIDs and three recovered test SIDs. Nested leave-one-SID-out selection excludes each outer-fold SID from threshold selection and router configuration, providing a fully held-out evaluation for every fold.

All controlled experiments begin from a standardized segmentation representation, enabling the temporal model, physiological training strategy, and adaptive router to be evaluated independently of upstream detector variation. GAI reuses this existing representation and introduces no additional sensing requirement.

\section{S6. Evaluation on Smartphone-Recorded Eye Video}

We further evaluate the trained model on 407 smartphone-recorded eye frames, producing 204 gaze updates at approximately 15\,FPS under changes in camera optics, illumination, viewpoint, and image quality. Detected pupils are converted to the binary representation used by the CNN--GRU and fused with a TEyeD-fitted centroid/ellipse regressor. A confidence term handles eyelid occlusion, while a One Euro filter stabilizes the final predictions.

\begin{figure*}[t]
\centering
\includegraphics[width=0.49\linewidth]{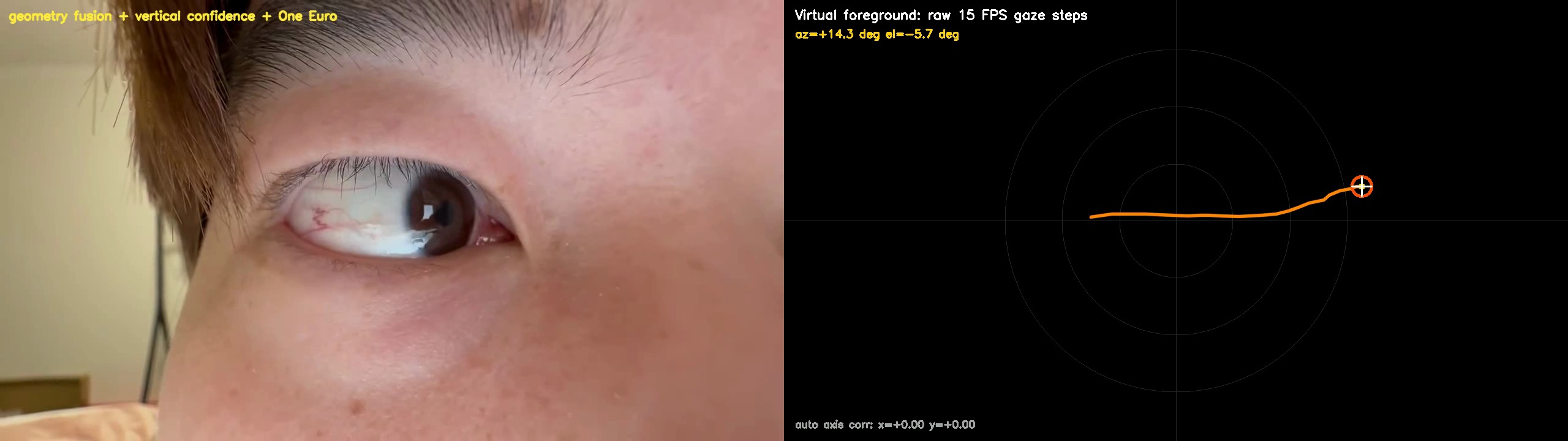}
\includegraphics[width=0.49\linewidth]{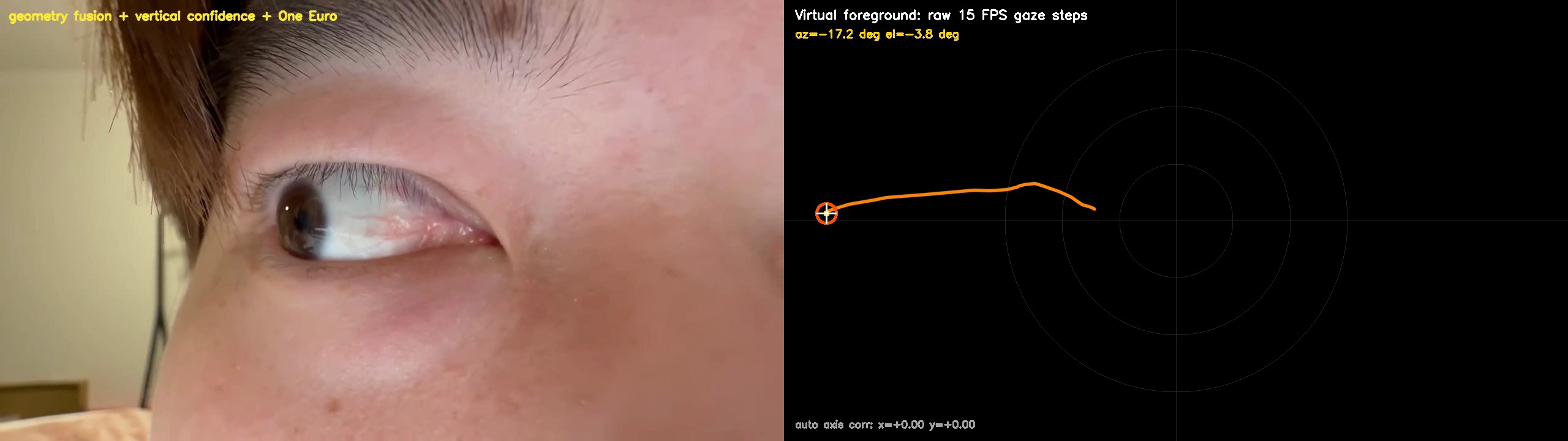}
\caption{Representative smartphone-video outputs for two opposite horizontal gaze directions. Each panel shows a captured eye frame and the corresponding filtered angular trajectory. The inferred direction consistently follows the visible pupil displacement, demonstrating effective horizontal response under a previously unseen consumer-device capture domain.}
\label{fig:supp_phone_video}
\end{figure*}

The fused horizontal prediction has a Pearson correlation of 0.965 with pupil-center motion; after filtering, the correlation remains 0.955 with an azimuth span of 31.77$^\circ$. Filtering reduces the median inter-update step from 0.612$^\circ$ to 0.435$^\circ$ and the P95 step from 2.099$^\circ$ to 1.483$^\circ$. These results demonstrate strong directional responsiveness, reduced frame-to-frame jitter, and stable transfer of the learned representation to consumer smartphone video.